\documentclass[11pt]{article}

\usepackage[final]{acl}

\usepackage{times}
\usepackage{latexsym}
\usepackage[T1]{fontenc}

\usepackage[utf8]{inputenc}

\usepackage{microtype}

\usepackage{inconsolata}

\usepackage{graphicx}
\usepackage{adjustbox}

\usepackage{expex}
\usepackage{amsmath}
\usepackage{booktabs}
\usepackage[table,xcdraw]{xcolor}
\usepackage{xspace}
\usepackage[capitalise,noabbrev]{cleveref}
\usepackage{multirow}  

\newcommand{\Fone}{F\textsubscript{1}\xspace}
\newcommand{\fonesd}[2]{#1\,\textsubscript{$\pm$#2}}

\newcommand{\union}{\texttt{union}\xspace}
\newcommand{\original}{\texttt{original}\xspace}
\newcommand{\halfpara}{\texttt{half-\allowbreak parallel}\xspace}
\newcommand{\halfdiverse}{\texttt{half-\allowbreak diverse}\xspace}

\newcommand{\luni}{\textsc{luni}\xspace}
\newcommand{\encname}{\textsc{ltz-E1}\xspace}
\newcommand{\vanilla}{\textsc{vanilla}\xspace}
\newcommand{\para}{\textsc{para}\xspace}
\newcommand{\diverse}{\textsc{diverse}\xspace}

\newcommand{\mini}{\texttt{mini}\xspace}
\newcommand{\base}{\texttt{base}\xspace}

\newcommand{\ner}{\textsc{NER}\xspace}
\newcommand{\tc}{\textsc{TC}\xspace}
\newcommand{\hc}{\textsc{HA}\xspace}
\newcommand{\lam}{$\textsc{LA}_{\textsc{mult}}$\xspace}
\newcommand{\lab}{$\textsc{LA}_{\textsc{bin}}$\xspace}
\newcommand{\id}{\textsc{ID}\xspace}
\newcommand{\sa}{\textsc{SA}\xspace}
\newcommand{\rte}{\textsc{RTE}\xspace}
\newcommand{\pos}{\textsc{PoS}\xspace}
\newcommand{\ic}{\textsc{IC}\xspace}
\newcommand{\rs}{R\textsubscript{std}@}
\newcommand{\ra}{R\textsubscript{any}@}

\usepackage{marginnote}

\usepackage{comment}

\title{Data Diversity Matters: How Varied Data Mixtures Lead to Robust Pretrained Language Models for Luxembourgish}
\author{
 \textbf{Anne-Marie Lutgen\textsuperscript{*,1},}
 \textbf{Felicia Körner\textsuperscript{*,2,3},}
 \textbf{Alistair Plum\textsuperscript{1}}\\
 \textbf{Christoph Purschke\textsuperscript{1},}
 \textbf{Barbara Plank\textsuperscript{2,3}}
\\
 \textsuperscript{1}University of Luxembourg, Luxembourg\\
 \textsuperscript{2}MaiNLP, Center for Information and Language Processing, LMU Munich, Germany\\
 \textsuperscript{3}Munich Center for Machine Learning (MCML), Munich, Germany\\
 {\small \textsuperscript{*}Equal contribution \quad
  \textbf{Correspondence:} \href{mailto:anne-marie.lutgen@uni.lu}{anne-marie.lutgen@uni.lu}}
}
\begin{document}
\maketitle
\begin{abstract}
In Natural Language Processing, linguistic variation is frequently treated as noise to be normalised rather than an inherent characteristic of language. This risks collapsing diversity rather than representing it. To instead intentionally include variation in model pretraining, we explore standard-variety alignment within a single language. Using Luxembourgish as a case study, we examine data including the orthographic standard and the non-standard variety. We pretrain encoder models varying in size and data mixture, and compare tokenisers trained on different mixtures. We analyse word-level alignment in the embedding space and evaluate models on different downstream tasks (standard and non-standard). Our main contribution is the first fine-grained analysis of several pretraining data strategies for Luxembourgish encoders with different amounts of variation. We find that diversity through training on \emph{non-parallel} data leads to a more aligned embedding space, and that training the tokeniser on data with more variation leads to improved robustness and performance. Finally, we present \luni, a new Luxembourgish encoder that is more robust to occurring variation than existing Luxembourgish encoders. 
\end{abstract}

\section{Introduction}\label{sec:intro}
Language modelling for small languages is challenging due to the lack of available resources. These challenges are exacerbated for non-standardised languages that exhibit a large number of variants. Often these variants are seen as ``noise'' in the data and as a practical nuisance \cite{nguyen-etal-2021-learning}. In contrast, we view variation as an inherent characteristic of language rather than the exception. Thus, non-standard language is an opportunity to incorporate linguistic variation into NLP models. Including variation can therefore enhance both model performance and the representation of linguistic diversity \cite{lutgen-etal-2026-variation}.

This paper provides a first fine-grained analysis of the impact of data characteristics (e.g., data mixing, tokenisation) on pretraining of encoder models for high-variety languages, focusing on Luxembourgish. To do so, (i) we propose \textit{standard-variety alignment} inspired by word alignment across languages \cite{NEURIPS2019_c04c19c2} and (ii) we analyse data effects on encoder pretraining. Instead of aligning languages, we aim to align the orthographic standard and its complement (all other plausible variants, which we refer to as the non-standard for simplicity)\footnote{Since Luxembourgish has no prestige variety, we do not construct a hierarchy of varieties with this dichotomy.} of the same language to create real-life augmented data to analyse its impact on pretraining and downstream performance. We investigate this idea for Luxembourgish, a small language that exhibits a high amount of variation and has limited data available for pretraining. Luxembourgish is not fully standardised yet, and despite existing spelling norms, written Luxembourgish shows substantial orthographic, lexical, syntactic, and regional variation partly due to limited language education in school.

We train encoder models varying in size and using different data mixtures to study the effect of scale and training data composition. We analyse the word-level alignment for Luxembourgish in the embedding space between standard lemmas and their corresponding real-life variants. To evaluate their performance, we fine-tune the models on Luxembourgish classification tasks, including the \textsc{ltzGLUE} dataset \cite{plum-etal-2026-ltzglue}, as well as an intent classification task and a \pos-tagging task \cite{lothritz-etal-2022-luxembert}.
We test the fine-tuned models on both a standard and non-standard test set to evaluate their robustness to variation. Furthermore, we study the effect of variation-aware data augmentation for tokeniser training data, comparing our tokeniser (trained on augmented data) to that of the recently released \encname models \cite{plum-etal-2026-ltzglue}, which are trained on raw data but otherwise identical. Finally, we compare our models, \encname, and two additional encoders for Luxembourgish to identify the best-performing model overall. We release \luni\!\footnote{\href{https://huggingface.co/collections/instilux/luni}{https://huggingface.co/collections/instilux/luni}} and code for future development.\!\footnote{\href{https://github.com/mainlp/lux-data-diversity}{https://github.com/mainlp/lux-data-diversity}}

Our contributions are the following, structured around three RQs: 
\begin{itemize}
    \item[(1)] \textbf{How does data diversity impact cross-variety word-level alignment (1.1), performance and robustness (1.2)?} We conduct a systematic analysis using four different pretraining data mixtures, examining how variation in data composition affects downstream task performance and word-embedding alignment (standard to non-standard). We find that \emph{diversity in the pretraining data is more important than parallel data} for alignment in the embedding space. 
    \item[(2)] \textbf{How does the tokeniser affect the downstream performance and robustness?} We compare models that are otherwise identical but differ only in tokeniser training data (augmented versus raw) to find that \emph{augmented tokeniser data leads to more equitable tokenisation of non-standard forms and more robust models}.
    \item[(3)] \textbf{Which encoder model is the best for Luxembourgish in terms of downstream performance and robustness?} We compare all models to find that \emph{\luni is the strongest model on standard and destandardised test data}. 
\end{itemize}
\begin{figure*}[htbp]
    \centering
    \includegraphics[clip, trim=0 1.7cm 0 0, width=1\textwidth]{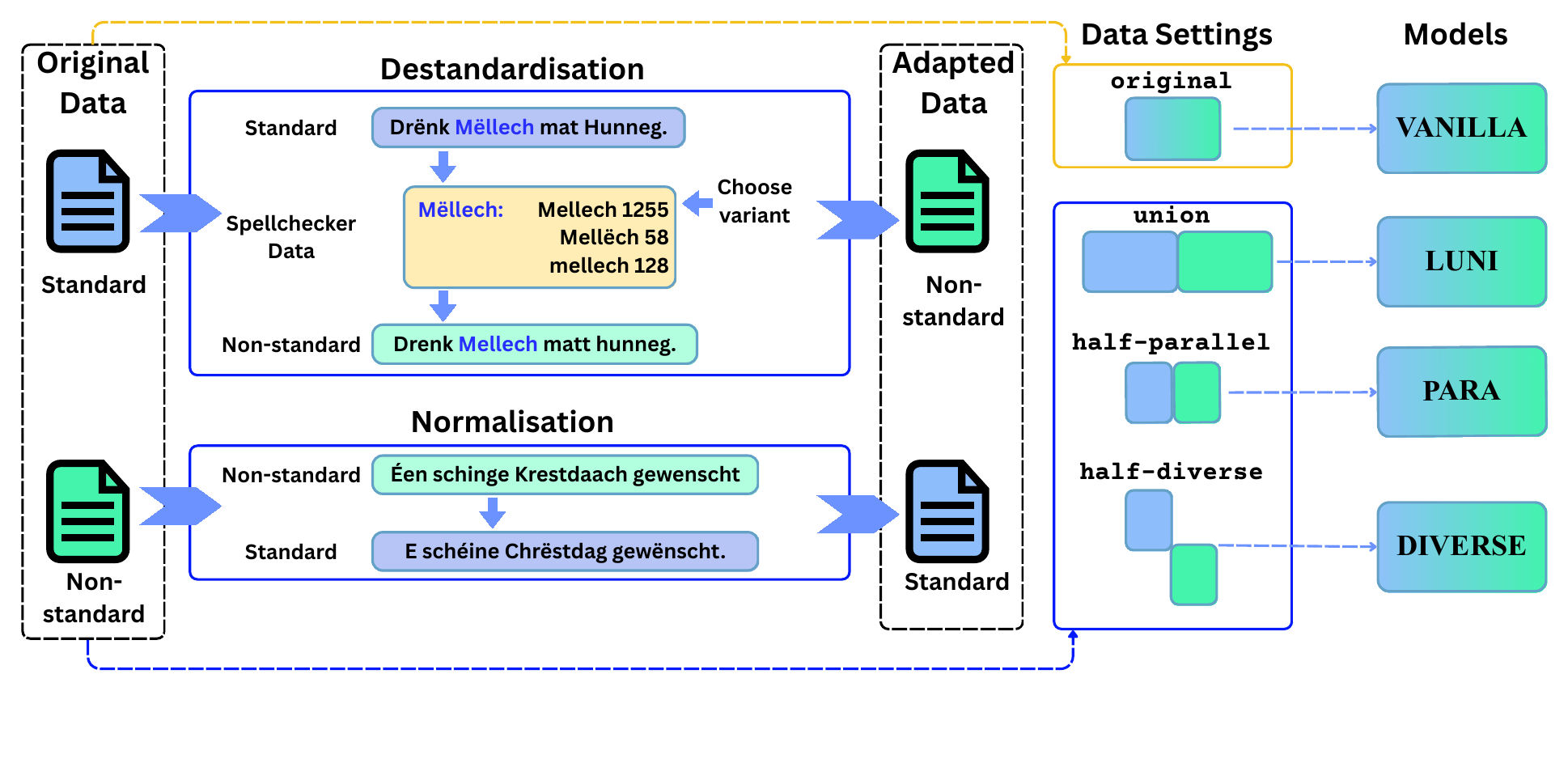}
    \caption{\textbf{Our approach:} starting with original data (\cref{sec:data-sources}), we destandardise standard data and normalise non-standard data (\cref{sec:data-manip}) to produce adapted data. We combine this adapted data with original data to construct different data settings (\cref{sec:settings}). Finally, each setting is used to train different models (\cref{sec:pretrain}).}
    \label{fig:bild}
\end{figure*}

\section{Related Works}\label{sec:relworks}
\subsection{Luxembourgish}
Though Luxembourgish is still an under-researched language, there is a growing body of work in both NLP and linguistics.

Since 1984, Luxembourgish has held the status of an official language in Luxembourg, alongside French and German as administrative languages, and is therefore situated in a multilingual society \cite{gilles_lux_2023}. The language is derived from a German dialect and has developed into a small language, covering all functional domains of a standard variety \cite{kloss1967abstand, Gilles1999}. It used to be a mainly spoken language; however, over the last 25 years, written usage has grown. The language is not fully standardised yet \cite{gilles_lux_2023}, but an orthography has existed since 1914 and was last updated in 2019 \cite{ZLS19}. Due to a lack of Luxembourgish grammar teaching in school, most people are not proficient in writing. Yet, since Luxembourgish is used increasingly in writing, this results in a broad spectrum of variation in written texts \cite{gilles_lux_2023} reflecting a write-as-you-speak strategy. Dialects, for example, use a similar strategy, with the difference that Luxembourgish does have an official orthography. Additionally, regional variants on the lexical, phonological and grammatical levels still exist, which results in a nationally levelled variety with small remnants of variation \cite{Gilles1999}. A high amount of variation is especially visible in informal domains, like user comments or messaging. In this complex multilingual society, a prestige variety of Luxembourgish does not exist; however, Luxembourgish is the preferred language in practice for native speakers \cite{purschke2020attitudes}. 

These aspects combined lead to a complex landscape of written data which exhibits a high amount of variation depending on the domain. For NLP, these aspects directly impact the ongoing research. Recently, efforts have been made to construct additional datasets, including \textsc{ltzGLUE} \cite{plum-etal-2026-ltzglue}, a collection of classification tasks in Luxembourgish, an NER dataset \cite{plum-etal-2026-llms-fix}, a generative benchmark \cite{plum-etal-2025-text} and the first treebank for Luxembourgish \cite{plum-etal-2024-luxbank-fix}. The first resources for several classification tasks were introduced by \citet{lothritz-etal-2022-luxembert}.

For Luxembourgish language models, different strategies have been employed. For encoder-based models, this includes data augmentation with partial translations of German text for \textsc{LuxemBERT} \cite{lothritz-etal-2022-luxembert} and a fine-tuned mBERT model for chatbot usage \cite{anastasiou-2022-enrich4all}. Generative models include \textsc{LuxT5}, which augments the training data with multilingual resources \cite{plum-etal-2025-text} and \textsc{LuxGPT}, which uses transfer learning from German \cite{bernardy2022}. Recently, a new model \encname by \citet{plum-etal-2026-ltzglue} was released, which is based on the \textsc{ModernBERT} \cite{warner-etal-2025-smarter} architecture. We follow the training setup closely, but additionally study the effect of including more variation in the training (both tokeniser and pretraining) to increase robustness and performance.

\subsection{Modelling Language Variation}
We now discuss related work on modelling language variation, which we group into two categories: arguments for modelling variation rather than normalising it, and data augmentation methods enabling the modelling of language variation.

\citet{hopton-aepli-2024-modeling} train a model on different Occitan dialects and use this to study representations of analogies aligned across dialects. Furthermore, they argue against the need for normalisation, instead showing that models trained on sufficient data are better equipped to handle variation. \citet{espana-bonet-etal-2024-elote-fix} analyse isomorphism in representations between 24 different Spanish varieties. They show that studying varieties in the embedding space allows insight into the diversity of Spanish, which might otherwise be treated as a monolith. Similarly, though more generally, \citet{al-sharou-etal-2021-towards} argue that orthographic variation is a type of ``noise'' that should be embraced, a view that we adopt in aiming to produce models with standard-variety alignment. 

Another line of work focuses on data augmentation for language varieties. \citet{aepli-sennrich-2022-improving} synthetically augment data by randomly noising characters, resulting in models more robust to orthographic variation. This method was successfully applied to a wide range of dialects and non-standard language varieties, including Bavarian, Occitan, and Low Saxon \cite{blaschke-etal-2023-manipulating-fix, blaschke-etal-2025-add}. \citet{bafna-etal-2025-dialup-fix}  synthetically induce phonological, morphological, and lexical diversity. \citet{lin-etal-2024-modeling} focus on orthographic variation in Nigerian Pidgin, developing a phonetic-theoretic framework to generate synthetic orthographic variation. These studies suggest that including synthetically generated variation in pretraining data leads to more robust models. Our method takes advantage of real-life (rather than synthetic) variation data to induce orthographic variation, and we perform a controlled study of pretraining on different data mixtures using this method.

\section{Methodology: Destandardisation \& Normalisation}\label{sec:data-manip}
In order to add or reduce variation in our training data, we use destandardisation and normalisation tools \cite{lutgen-etal-2025-neural}. With the normalisation pipeline \textit{spellux},\!\footnote{\href{https://github.com/questoph/spellux}{https://github.com/questoph/spellux}} we transform non-standard forms into (orthographic) standard forms. The multi-stage pipeline uses a word embedding model, a correction dictionary, a tf-idf matrix and the Norvig spelling corrector to find the correct spelling \cite{purschke2020attitudes}. \cref{fig:bild} illustrates the normalisation process with a real-life example. \citet{lutgen-etal-2025-neural} report an \Fone score of around 60\% in their normalisation benchmark for \textit{spellux}. In turn, destandardisation aims to inject variation based on real-life variation patterns, as \cref{fig:bild} depicts. We use the destandardisation algorithm by \citet{lutgen-etal-2025-neural} which is based on data provided by \textit{Spellchecker.lu},\!\footnote{\href{https://spellchecker.lu}{https://spellchecker.lu}} a semi-automatic spellchecking website widely used in Luxembourg. 

The \textit{Spellchecker.lu} data provides a dictionary with spelling variants per lemma and the frequency of use of each variant, indicated in \cref{fig:bild} as \textit{Spellchecker Data}. By replacing words in a text with a spelling variant based on usage frequency, we introduce real-life variation into the data. Each word is processed sequentially and replaced with a frequency-based variant if its lemma appears in the orthographic lexicon. \citet{lutgen-etal-2025-neural} have shown that this method is beneficial for creating training data for normalisation purposes. As a result, this destandardisation method enables us to successfully model real-life variation patterns of Luxembourgish. \cref{app:wer_cer} reports WER and CER scores per data source relative to the standard version. The WER (69\%--84\%) confirms a consistently high inclusion of variation, and the CER (13\%--17\%) indicates that variants are lexically similar but distinct.

\begin{table}
\centering
\small
\begin{tabular}{llr}
\toprule
\textbf{Source} & \textbf{Category} & \multicolumn{1}{l}{\textbf{Tokens (M)}} \\
\midrule
\midrule
Wikipedia & standard & 11.4 \\
LOD & standard & 0.8 \\
Chamber & standard & 23.8 \\
RTL News & standard & 52.3 \\
RTL Radio & standard & 25.2 \\
Web & standard & 23.2 \\
Podcasts & standard & 51.5\\
\midrule
RTL Comments &  non-standard & 77.9 \\
Webchat & non-standard & 21.0 \\
\midrule
\midrule
\textbf{Total} & & 287.1 \\
\bottomrule
\end{tabular}
\caption{\textbf{Tokens (M) per pretraining data source.} $188.2/287.1$M tokens are categorised as ``standard''.
}
\label{tab:pretraining-counts}
\end{table}

\section{Pretraining Data}
\subsection{Sources}\label{sec:data-sources}
We follow \citet{plum-etal-2026-ltzglue} to compile our pretraining data from various Luxembourgish sources. A large portion of the data is provided by RTL,\!\footnote{\href{https://rtl.lu}{https://rtl.lu}} the primary Luxembourgish news broadcaster. For our purposes, we additionally categorise the data sources as ``standard'' and ``non-standard'', by which we mean the orthographic standard.

The standard category includes transcriptions of radio interviews (RTL Radio), as well as articles spanning from 2008 to 2024 (RTL News). We also include web crawls: 1M sentences from the Leipzig Corpora Collection (\citealp{goldhahn-etal-2012-building}, Web, excluding RTL), a complete crawl of Luxembourgish Wikipedia up to October 2023 (Wikipedia), and example sentences from the Luxembourgish Online Dictionary (LOD),\!\footnote{\href{https://lod.lu}{https://lod.lu}} retrieved in March 2024. Finally, we include transcriptions of podcasts (Podcasts) as well as political speeches and debates from the Chambre des Députés (Chamber). Most texts are either written by professional writers or are part of a more formal domain, resulting in texts written in the orthographic standard. 

In the non-standard category are datasets of online comments, either provided by RTL from their comments sections (RTL Comments) or from a web chat called \textit{Luxusbuerg} (Webchat). In informal domains, like user comments, a write-as-you-speak strategy is used, which introduces a high amount of orthographic variation to the dataset. 

We discard sentences with fewer than three words (tokenised by whitespace), leaving 11.7M sentences, corresponding to about $287.1$M tokens. Token counts per source can be found in \cref{tab:pretraining-counts}.
\begin{table}
\centering
\small
\setlength{\tabcolsep}{4pt}
\begin{tabular}{lrrrr}
\toprule
& \multicolumn{2}{c}{\textbf{Std. Forms}} & \multicolumn{2}{c}{\textbf{Variants}} \\
\cmidrule(lr){2-3} \cmidrule(lr){4-5}
\textbf{Corpus} & \textbf{unique} & \textbf{\%} & \textbf{unique} & \textbf{\%} \\
\midrule
Lexicon & $27{,}770$ & — & $74{,}870$ & — \\
\cmidrule(lr){1-5}
\union       & $27{,}409$ & \textit{98.7} & $73{,}932$ & \textit{98.7} \\
\halfdiverse & $27{,}241$ & \textit{98.1} & $72{,}228$ & \textit{96.5} \\
\halfpara    & $27{,}043$ & \textit{97.4} & $73{,}404$ & \textit{98.0} \\
\original     & $27{,}307$ & \textit{98.3} & $69{,}299$ & \textit{92.6} \\
\bottomrule
\end{tabular}
\caption{\textbf{Unique standard forms and variants in the orthographic lexicon and data settings.} Percentages indicate fraction of lexicon entries appearing in each setting.}\label{tab:corpus-stats}
\end{table}

\subsection{Settings}\label{sec:settings}
We train on four different data settings. Our control setting is \original, in which the data described in \cref{sec:data-sources} are left unchanged. In all other settings, we destandardise standard sequences, and standardise non-standard sequences via the normaliser (\cref{sec:data-manip}). \cref{tab:corpus-stats} shows the counts of unique standard forms and variants appearing in each of the resulting corpora, and the coverage of entries in the orthographic lexicon. As shown in \cref{fig:bild}, this results in \union, a dataset twice the size of \original. We compare two downsampling methods for fixed token budgets (\halfpara and \halfdiverse), both for better comparison with the unchanged data, and to inform decisions in constrained data settings.

\begin{itemize}
\item \original: the unchanged pretraining data described in \cref{sec:data-sources}, totalling $11.7$M sequences. We name the model trained with this data setup \vanilla.
\item \union: each data source and its standardised or destandardised variant, totalling $23.4$M sequences (i.e., $2\times$\original in size). We train \luni on this augmented dataset. 
\item \halfpara: \union subsampled to $11.7$M sequences, retaining parallel standard and non-standard sequence pairs. \para is the model trained on this data setting. 
\item \halfdiverse: \union subsampled to $11.7$M sequences, retaining each sequence only once, i.e., there is no alignment across standard and non-standard sequence pairs. The model \diverse is trained on this setup.
\end{itemize}

We consider \halfdiverse ``diverse'' data, where this subsampling method retains more structurally and semantically diverse sequences compared to the \halfpara setting, which consists of pairs of parallel sequences.
\begin{table}
\small
\begin{tabular}{lll}
\toprule
\textbf{Model} & \textbf{Tokeniser Data} & \textbf{Pretraining Data} \\
\midrule
\textbf{\luni} & \union & \union \\
\textbf{\diverse} & \union & \halfdiverse \\
\textbf{\para} & \union & \halfpara \\
\textbf{\vanilla} & \union & \original \\
\textbf{\encname} & \original & \original \\
\bottomrule
\end{tabular}
\caption{\textbf{Data settings used for our models and tokeniser, compared to \encname.}}\label{tab:model_overview}
\end{table}

\section{Models}
\subsection{Model Pretraining}\label{sec:pretrain}
We train two sizes of encoder models: \mini, with 42M non-embedding parameters and \base, with 110M non-embedding parameters. We follow the training setup of \citet{plum-etal-2026-ltzglue}, who apply the Ettin recipe \cite{weller2025seqvsseqopen} based on \textsc{ModernBERT} \cite{warner-etal-2025-smarter} (see \cref{app:arch} for more pretraining details). \textsc{ModernBERT} is an updated variant of \textsc{BERT} \cite{devlin-etal-2019-bert}, with changes mostly for efficiency and increased context length; typical features of encoders like the masked-language modelling objective are retained.

All pretraining corpora are shuffled (i.e., we do not specifically retain parallel pairing in our parallel data settings) and we train for 10 epochs. We train four variants with different pretraining data mixtures (described in \cref{sec:settings}) for each encoder size, totalling eight models. 

We also follow \citet{plum-etal-2026-ltzglue} in our tokeniser training setup and architecture\textemdash 
all eight models share a GPTNeoXTokenizerFast tokeniser \cite{black-etal-2022-gpt},\!\footnote{\href{https://huggingface.co/docs/transformers/v4.57.3/en/model_doc/gpt_neox}{https://huggingface.co/docs/transformers/v4.57.3/en/\\model\_doc/gpt\_neox}} which is a BPE-based tokeniser. We use a minimum frequency of two and a vocabulary size of 50,368.

\subsection{Tokeniser Training Data Effect: \encname}
To study the effect of tokeniser training data, we compare \encname-\mini and \encname-\base \cite{plum-etal-2026-ltzglue} to \vanilla-\mini and \vanilla-\base. \encname models are architecturally equivalent and share the \emph{same pretraining data and training setup} as \vanilla. They differ only in tokeniser training data: \encname models' tokeniser was trained on \original, whereas \vanilla models' tokeniser was trained on \union. \cref{tab:model_overview} provides a summary of the model and tokeniser training data and \cref{sec:settings} describes data settings.

\section{Word-Level Alignment Analysis}
To analyse the word-level alignment between standard forms and variants in our encoders, we use data from \textit{Spellchecker.lu} (see \cref{sec:data-manip}). We measure retrieval performance based on embedding similarity. To compute embeddings for each word form (variant and standard), we first insert the word into three templates:
\begin{itemize}
    \item[1)] \textit{Dat Wuert ass \_\_\_} \\
    `The word is \_\_\_'
    \item[2)] \textit{Hien huet \_\_\_ gesot} \\
    `He said \_\_\_'
    \item[3)] \textit{Mir schwätzen iwwer \_\_\_.} \\ 
    `We are talking about \_\_\_.'
\end{itemize}

For each resulting sentence, we mean-pool the final-layer hidden states over the word's tokens and apply L2 normalisation. 

Using these embeddings, we retrieve the most similar forms for each variant via cosine similarity. The retrieval is correct if the result is its standard form, or any of its variants; note that self-retrieval is counted as incorrect. We average over templates and report recall@1 (denoted \ra1) and recall@10 (\ra10). We also evaluate a stricter formulation, where only retrieving the standard form is correct, denoted \rs1 and \rs10.

As the presence or absence of a particular variant in our data settings may confound results, we restrict analysis to the $68{,}704$ variants that occur in the intersection of our data settings.

\section{Supervised Tasks}\label{sec:tasks}
To complement our word-level alignment analysis, we evaluate models on a series of supervised tasks for Luxembourgish. We primarily use \textsc{ltzGLUE}, a GLUE-style benchmark \cite{plum-etal-2026-ltzglue}, which includes named entity recognition (\ner), topic classification (\tc), headline acceptability (\hc), linguistic acceptability (\lab and \lam denote the binary and multi-class variants, respectively), intent detection (\id), sentiment analysis (\sa), and recognising textual entailment (\rte). We also evaluate intent classification (\ic) and \pos-tagging (\pos) \cite{lothritz-etal-2022-luxembert}. \cref{app:task-desc} contains task descriptions and evaluation details.

We conduct hyperparameter sweeps for each model/task combination using the development set of the respective task. We also report scores for \textsc{LuxemBERT} \cite{lothritz-etal-2022-luxembert}, another Luxembourgish encoder, and \textsc{mmBERT}-\base \cite{marone2025mmbertmodernmultilingualencoder}, which is a multilingual encoder with a very similar architecture to ours. To keep experiments feasible, we use hyperparameters from \citet{plum-etal-2026-ltzglue} for \textsc{LuxemBERT} and \textsc{mmBERT}-\base, and sweep only for \ic and \pos, as they lack known best hyperparameters. Sweeps are detailed in \cref{app:sweeps}.

We fine-tune and test all models on standard data. We additionally test on destandardised test data, applying the destandardisation method from \cref{sec:data-manip} to the test sets. However, we do not destandardise linguistic acceptability tasks \lab and \lam, as this would risk their validity.

\subsection{ASO Testing}\label{sec:aso}
To compare models across fine-tuning seeds, we apply Almost Stochastic Order testing (ASO; \citealp{del2018optimal, dror-etal-2019-deep-fix}). ASO testing was proposed to compare score distributions of deep learning models across sources of randomness such as random seeds. ASO estimates $\varepsilon$ (model A, model B), which quantifies how far model A is from consistently outperforming model B. $\varepsilon_{\min}$ is a bootstrapped upper bound of $\varepsilon$. See \cref{app:aso-details} for more details on how $\varepsilon_{\min}$ is computed. We follow \citet{ulmer2022deep} in counting $\varepsilon_{\min}$(model A, model B) < 0.2 as model A ``winning'' against model B, and model B ``losing'' to model A.

We use the implementation by \citet{ulmer2022deep},\!\footnote{\href{https://pypi.org/project/deepsig}{https://pypi.org/project/deepsig}, version 1.2.9} following standard convention with 1,000 bootstrap iterations, and a confidence level of 0.95 ($\alpha=0.05$). We apply Bonferroni correction across tasks and across pairwise model comparisons within each task.

\section{Results}
\subsection{RQ1.1: How does data diversity impact cross-variety word alignment?}\label{sec:results-alignment}
\begin{table}[ht]
\scriptsize
\center
\resizebox{\linewidth}{!}{
\begin{tabular}{p{6pt}lrrrr}
\toprule
\textbf{} & \textbf{Model} & \textbf{R\textsubscript{any}@1} & \textbf{R\textsubscript{any}@10} & \textbf{R\textsubscript{std}@1} & \textbf{R\textsubscript{std}@10} \\
\midrule
\multirow{4}{*}{\rotatebox{90}{\mini}}
 & \luni & \cellcolor[HTML]{A4DAC0}31.8 & \cellcolor[HTML]{91D3B3}59.5 & \cellcolor[HTML]{B6E1CC}10.0 & \cellcolor[HTML]{ADDEC6}23.1 \\
 & \diverse & \cellcolor[HTML]{C3E7D5}29.6 & \cellcolor[HTML]{B0DFC8}57.2 & \cellcolor[HTML]{C5E8D7}9.7 & \cellcolor[HTML]{B3E0CA}22.9 \\
 & \para & \cellcolor[HTML]{C4E7D6}29.5 & \cellcolor[HTML]{B9E3CE}56.5 & \cellcolor[HTML]{FAFDFB}8.7 & \cellcolor[HTML]{FFFFFF}20.6 \\
 & \vanilla & \cellcolor[HTML]{FFFFFF}25.3 & \cellcolor[HTML]{FFFFFF}51.2 & \cellcolor[HTML]{FFFFFF}8.6 & \cellcolor[HTML]{E5F4ED}21.4 \\
\midrule
\multirow{4}{*}{\rotatebox{90}{\base}}
 & \luni & \cellcolor[HTML]{57BB8A}37.3 & \cellcolor[HTML]{57BB8A}63.9 & \cellcolor[HTML]{57BB8A}11.8 & \cellcolor[HTML]{57BB8A}25.7 \\
 & \diverse & \cellcolor[HTML]{8CD1AF}33.5 & \cellcolor[HTML]{84CDA9}60.5 & \cellcolor[HTML]{6CC499}11.4 & \cellcolor[HTML]{67C295}25.2 \\
 & \para & \cellcolor[HTML]{A4DAC0}31.8 & \cellcolor[HTML]{A9DCC3}57.7 & \cellcolor[HTML]{D5EEE2}9.4 & \cellcolor[HTML]{E1F3EA}21.5 \\
 & \vanilla & \cellcolor[HTML]{D6EFE3}28.2 & \cellcolor[HTML]{E1F3EA}53.5 & \cellcolor[HTML]{CBEADA}9.6 & \cellcolor[HTML]{CAEADA}22.2 \\
\bottomrule
\end{tabular}
}
\caption{\textbf{Retrieval scores (in \%) for the variant embeddings.} \ra1, \ra10 denote recall of the standard form \emph{or variant} in the top 1 and top 10 results, respectively; \rs1, \rs10 denote recall of the standard form only.}\label{tab:word-alignment}
\end{table}

\begin{table*}[t]
\centering
\resizebox{\textwidth}{!}{%
\begin{tabular}{llcccccccccc}
\toprule
\textbf{} & \textbf{Model} & \textbf{\hc} & \textbf{\lab} & \textbf{\lam} & \textbf{\ner} & \textbf{\rte} & \textbf{\sa} & \textbf{\id} & \textbf{\tc} & \textbf{\ic} & \textbf{\pos} \\
\midrule
\multirow{5}{*}{\mini}
 & \luni & \cellcolor[HTML]{C2E6D5}\fonesd{73.3}{0.7} & \cellcolor[HTML]{93D3B4}\fonesd{92.6}{0.2} & \cellcolor[HTML]{83CDA9}\fonesd{92.6}{0.2} & \cellcolor[HTML]{F1FAF6}\fonesd{88.2}{0.6} & \cellcolor[HTML]{FFFFFF}\fonesd{63.0}{9.6} & \cellcolor[HTML]{F8FCFA}\fonesd{51.0}{3.8} & \cellcolor[HTML]{F5FBF8}\fonesd{72.8}{5.3} & \cellcolor[HTML]{E9F6F0}\fonesd{98.1}{0.3} & \cellcolor[HTML]{D0ECDE}\fonesd{56.0}{2.6} & \cellcolor[HTML]{E3F4EC}\fonesd{85.7}{0.0} \\
 & \diverse & \cellcolor[HTML]{CDEBDC}\fonesd{72.1}{0.4} & \cellcolor[HTML]{8ED1B0}\fonesd{92.7}{0.1} & \cellcolor[HTML]{8AD0AD}\fonesd{92.4}{0.5} & \cellcolor[HTML]{DEF1E8}\fonesd{88.6}{0.2} & \cellcolor[HTML]{CEEBDD}\fonesd{66.6}{5.1} & \cellcolor[HTML]{EAF6F0}\fonesd{51.8}{1.0} & \cellcolor[HTML]{FFFFFF}\fonesd{71.6}{8.0} & \cellcolor[HTML]{DEF2E8}\fonesd{98.2}{0.3} & \cellcolor[HTML]{D6EEE3}\fonesd{55.0}{5.7} & \cellcolor[HTML]{E1F3EA}\fonesd{85.7}{0.1} \\
 & \para & \cellcolor[HTML]{C6E8D7}\fonesd{72.9}{0.3} & \cellcolor[HTML]{9AD6B8}\fonesd{92.4}{0.4} & \cellcolor[HTML]{8ED1B0}\fonesd{92.2}{0.2} & \cellcolor[HTML]{FFFFFF}\fonesd{88.0}{0.1} & \cellcolor[HTML]{D0ECDF}\fonesd{66.4}{3.5} & \cellcolor[HTML]{E0F2E9}\fonesd{52.3}{0.0} & \cellcolor[HTML]{D7EFE3}\fonesd{76.6}{8.3} & \cellcolor[HTML]{FFFFFF}\fonesd{98.0}{0.3} & \cellcolor[HTML]{BFE5D2}\fonesd{58.6}{4.1} & \cellcolor[HTML]{FFFFFF}\fonesd{85.4}{0.3} \\
 & \vanilla & \cellcolor[HTML]{C4E7D6}\fonesd{73.1}{0.2} & \cellcolor[HTML]{86CEAB}\fonesd{93.0}{0.1} & \cellcolor[HTML]{8ED1B0}\fonesd{92.2}{0.3} & \cellcolor[HTML]{E1F3EA}\fonesd{88.5}{0.1} & \cellcolor[HTML]{B5E1CC}\fonesd{68.4}{2.7} & \cellcolor[HTML]{D9F0E5}\fonesd{52.7}{2.5} & \cellcolor[HTML]{C9E9D9}\fonesd{78.4}{2.1} & \cellcolor[HTML]{CCEADC}\fonesd{98.3}{0.5} & \cellcolor[HTML]{BFE5D2}\fonesd{58.5}{4.3} & \cellcolor[HTML]{BDE4D1}\fonesd{86.0}{0.2} \\
 & \textsc{ltz-E1} & \cellcolor[HTML]{C0E5D3}\fonesd{73.6}{0.5} & \cellcolor[HTML]{8FD2B1}\fonesd{92.7}{0.4} & \cellcolor[HTML]{92D3B3}\fonesd{92.1}{0.3} & \cellcolor[HTML]{DEF2E8}\fonesd{88.6}{0.2} & \cellcolor[HTML]{E4F4EC}\fonesd{65.0}{7.1} & \cellcolor[HTML]{C7E8D8}\fonesd{53.7}{1.4} & \cellcolor[HTML]{ACDEC5}\fonesd{82.0}{1.9} & \cellcolor[HTML]{B5E1CC}\fonesd{98.4}{0.1} & \cellcolor[HTML]{CBEADB}\fonesd{56.7}{4.5} & \cellcolor[HTML]{F0F9F4}\fonesd{85.5}{0.1} \\
\midrule
\multirow{5}{*}{\base}
 & \luni & \cellcolor[HTML]{9BD7BA}\fonesd{77.8}{0.2} & \cellcolor[HTML]{57BB8A}\fonesd{94.5}{0.3} & \cellcolor[HTML]{57BB8A}\fonesd{94.3}{0.3} & \cellcolor[HTML]{62BF91}\fonesd{90.8}{0.1} & \cellcolor[HTML]{E7F5EE}\fonesd{64.7}{6.5} & \cellcolor[HTML]{57BB8A}\fonesd{59.9}{0.9} & \cellcolor[HTML]{74C79E}\fonesd{89.0}{10.4} & \cellcolor[HTML]{79C9A2}\fonesd{98.8}{0.6} & \cellcolor[HTML]{A6DBC1}\fonesd{62.3}{1.5} & \cellcolor[HTML]{B5E1CC}\fonesd{86.1}{0.1} \\
 & \diverse & \cellcolor[HTML]{B3E0CA}\fonesd{75.1}{0.5} & \cellcolor[HTML]{6FC59B}\fonesd{93.7}{0.1} & \cellcolor[HTML]{82CCA8}\fonesd{92.7}{0.4} & \cellcolor[HTML]{A0D8BD}\fonesd{89.7}{0.3} & \cellcolor[HTML]{D1EDDF}\fonesd{66.3}{5.3} & \cellcolor[HTML]{86CEAB}\fonesd{57.3}{1.9} & \cellcolor[HTML]{57BB8A}\fonesd{92.7}{2.8} & \cellcolor[HTML]{88CFAC}\fonesd{98.7}{0.3} & \cellcolor[HTML]{B5E1CC}\fonesd{60.0}{3.2} & \cellcolor[HTML]{C2E6D4}\fonesd{86.0}{0.0} \\
 & \para & \cellcolor[HTML]{B4E1CB}\fonesd{75.0}{0.9} & \cellcolor[HTML]{60BF90}\fonesd{94.2}{0.1} & \cellcolor[HTML]{5EBE8F}\fonesd{94.1}{0.2} & \cellcolor[HTML]{A4DABF}\fonesd{89.6}{0.4} & \cellcolor[HTML]{CCEADC}\fonesd{66.7}{7.0} & \cellcolor[HTML]{95D4B5}\fonesd{56.4}{2.1} & \cellcolor[HTML]{A1D9BE}\fonesd{83.3}{6.4} & \cellcolor[HTML]{5ABC8C}\fonesd{99.0}{0.2} & \cellcolor[HTML]{B2E0CA}\fonesd{60.5}{4.0} & \cellcolor[HTML]{A8DCC2}\fonesd{86.2}{0.1} \\
 & \vanilla & \cellcolor[HTML]{97D5B7}\fonesd{78.3}{1.0} & \cellcolor[HTML]{57BB8A}\fonesd{94.5}{0.2} & \cellcolor[HTML]{5FBE8F}\fonesd{94.0}{0.3} & \cellcolor[HTML]{93D3B4}\fonesd{89.9}{0.2} & \cellcolor[HTML]{BAE3CF}\fonesd{68.1}{3.2} & \cellcolor[HTML]{99D6B8}\fonesd{56.2}{3.2} & \cellcolor[HTML]{88CFAC}\fonesd{86.5}{12.2} & \cellcolor[HTML]{57BB8A}\fonesd{99.0}{0.1} & \cellcolor[HTML]{B3E0CA}\fonesd{60.4}{3.8} & \cellcolor[HTML]{A9DCC3}\fonesd{86.2}{0.1} \\
 & \textsc{ltz-E1} & \cellcolor[HTML]{EEF8F3}\fonesd{68.3}{1.7} & \cellcolor[HTML]{9ED8BB}\fonesd{92.2}{0.3} & \cellcolor[HTML]{88CFAC}\fonesd{92.5}{0.2} & \cellcolor[HTML]{93D3B4}\fonesd{89.9}{0.1} & \cellcolor[HTML]{BCE4D0}\fonesd{67.9}{1.4} & \cellcolor[HTML]{C9E9D9}\fonesd{53.6}{0.7} & \cellcolor[HTML]{B7E2CD}\fonesd{80.6}{4.4} & \cellcolor[HTML]{97D5B7}\fonesd{98.6}{0.2} & \cellcolor[HTML]{FFFFFF}\fonesd{48.8}{3.5} & \cellcolor[HTML]{C8E9D9}\fonesd{85.9}{0.1} \\
\midrule
\multirow{2}{*}{}
 & \textsc{LuxemBERT} & \cellcolor[HTML]{FFFFFF}\fonesd{66.4}{0.0} & \cellcolor[HTML]{FFFFFF}\fonesd{89.2}{0.2} & \cellcolor[HTML]{FFFFFF}\fonesd{88.0}{0.7} & \cellcolor[HTML]{6EC49A}\fonesd{90.6}{0.1} & \cellcolor[HTML]{93D3B4}\fonesd{71.0}{0.3} & \cellcolor[HTML]{A8DCC2}\fonesd{55.4}{2.0} & \cellcolor[HTML]{5FBE8F}\fonesd{91.7}{0.1} & \cellcolor[HTML]{8BD0AE}\fonesd{98.7}{0.2} & \cellcolor[HTML]{57BB8A}\fonesd{74.4}{2.7} & \cellcolor[HTML]{AFDFC8}\fonesd{86.1}{0.2} \\
 & \textsc{mmBERT} & \cellcolor[HTML]{57BB8A}\fonesd{85.6}{1.6} & \cellcolor[HTML]{E5F5ED}\fonesd{90.0}{0.1} & \cellcolor[HTML]{C0E5D3}\fonesd{90.4}{0.7} & \cellcolor[HTML]{57BB8A}\fonesd{91.0}{0.2} & \cellcolor[HTML]{57BB8A}\fonesd{75.4}{2.4} & \cellcolor[HTML]{FFFFFF}\fonesd{50.6}{2.0} & \cellcolor[HTML]{CAE9DA}\fonesd{78.3}{7.2} & \cellcolor[HTML]{61BF91}\fonesd{98.9}{0.3} & \cellcolor[HTML]{8BD0AE}\fonesd{66.4}{2.5} & \cellcolor[HTML]{57BB8A}\fonesd{87.0}{0.1} \\
\bottomrule
\end{tabular}
}
\caption{\textbf{Test \Fone scores (\fonesd{mean}{std} over three seeds) across tasks and models.}}
\label{tab:results}
\end{table*}

We start with cross-variety word alignment, where the retrieval scores in \cref{tab:word-alignment} show that the variant embeddings benefit not only from larger model capacity and data amount, but also from sequence diversity in \union and \halfdiverse.

The top-scoring model is \luni-\base with a retrieval score of 63.9\% (\ra10), trained on \union, i.e., parallel data (standard and non-standard), with twice as much data as the other models. Unsurprisingly, with the increase in training data, the variants and standard forms are more aligned in the embedding space. This confirms that augmenting data via destandardisation and normalisation can successfully lead to cross-variety alignment. \luni-\mini achieves a strong score of 59.5\% (\ra10); however, the increase in model size from \mini to \base also increases word-level alignment in the embedding space. 

Surprisingly, given controlled data amounts, diversity matters more than parallelism for cross-variety alignment. \diverse-\base has a higher score with 60.5\% (\ra10) than \para-\base (57.7\% \ra10). Furthermore, data diversity can help mitigate smaller model capacity; \diverse-\mini outperforms \vanilla-\base.

These results also generally hold for the stricter setup, R\textsubscript{std}, in which we evaluate whether the standard form for a particular variant was retrieved. The only exception is that \vanilla slightly outperforms \para (for both sizes at \rs10, and for base at \rs1). This suggests that the different training settings do not result in a difference in models preferring the standard form.

\subsection{RQ1.2: How does data diversity impact performance and robustness?}\label{sec:RQ1}
To study the effect of our training data mixtures we compare models \diverse, \para, and \vanilla, excluding \luni to keep the pretraining token budget fixed. ASO results (both standard and destandardised tasks) are shown in \cref{app:RQ1}.

Results in \cref{tab:results} show that most models perform similarly on standard data. The \base models outperform their \mini counterparts: \para-\base dominates \para-\mini on 7/10 tasks, \diverse-\base dominates \diverse-\mini on 7/10 tasks, and \vanilla-\base dominates \vanilla-\mini on 5/10 tasks, with the rest tied (\vanilla-\mini never dominates \vanilla-\base).

Within sizes, \vanilla has a slight edge. Comparing only \mini models, \vanilla-\mini has six wins and no losses, \diverse-\mini wins twice and loses four times, and \para-\mini wins only once and loses five times. Comparing only \base models, \vanilla-\base wins five times with no losses, \para-\base wins three times and loses twice, \diverse-\base wins once and loses seven times.

On the destandardised test data (results in \cref{tab:results_destand}), \vanilla models suffer from a clear disadvantage. The \base model loses to \diverse and \para on five and four out of eight tasks, respectively, and beats \para only once. \vanilla-\mini loses to \diverse and \para on six and five tasks, respectively, beating \para only once.

The data settings \halfpara and \halfdiverse both result in models robust to variation, but show no clear winner across tasks. \para-\base beats \diverse-\base on \sa and \tc and loses to \diverse-\base on \pos and \id; \para-\mini beats \diverse-\mini on \hc and loses to \diverse-\mini on \pos and \ner.

\begin{table*}[t]
\centering
\resizebox{\textwidth}{!}{%
\begin{tabular}{llcccccccccccccccc}
\toprule
\textbf{} & 
  & \multicolumn{2}{c}{\textbf{\hc}}
  & \multicolumn{2}{c}{\textbf{\ner}}
  & \multicolumn{2}{c}{\textbf{\rte}}
  & \multicolumn{2}{c}{\textbf{\sa}}
  & \multicolumn{2}{c}{\textbf{\id}}
  & \multicolumn{2}{c}{\textbf{\tc}}
  & \multicolumn{2}{c}{\textbf{\ic}}
  & \multicolumn{2}{c}{\textbf{\pos}} \\
\cmidrule(lr){3-4}\cmidrule(lr){5-6}\cmidrule(lr){7-8}\cmidrule(lr){9-10}\cmidrule(lr){11-12}\cmidrule(lr){13-14}\cmidrule(lr){15-16}\cmidrule(lr){17-18}
 & \textbf{Model} & \Fone & $\Delta$ & \Fone & $\Delta$ & \Fone & $\Delta$ & \Fone & $\Delta$ & \Fone & $\Delta$ & \Fone & $\Delta$ & \Fone & $\Delta$ & \Fone & $\Delta$ \\
\midrule
\multirow{5}{*}{\mini}
 & \luni
  & \cellcolor[HTML]{A9DCC3}\fonesd{71.3}{1.6}
  & \cellcolor[HTML]{FBECEB}$-2.0$
  & \cellcolor[HTML]{99D6B8}\fonesd{83.2}{1.3}
  & \cellcolor[HTML]{F9E1DF}$-5.0$
  & \cellcolor[HTML]{99D6B8}\fonesd{67.7}{2.5}
  & \cellcolor[HTML]{FFFFFF}$+4.8$
  & \cellcolor[HTML]{B3E0CA}\fonesd{47.3}{6.6}
  & \cellcolor[HTML]{F8DCDA}$-3.7$
  & \cellcolor[HTML]{C0E5D3}\fonesd{74.3}{2.4}
  & \cellcolor[HTML]{FBEBEA}$+1.5$
  & \cellcolor[HTML]{66C195}\fonesd{96.5}{0.7}
  & \cellcolor[HTML]{FDF7F6}$-1.7$
  & \cellcolor[HTML]{CCEADB}\fonesd{36.7}{1.4}
  & \cellcolor[HTML]{EEA59F}$-19.3$
  & \cellcolor[HTML]{D3EDE0}\fonesd{60.3}{0.3}
  & \cellcolor[HTML]{ED9E97}$-25.3$ \\
 & \diverse
  & \cellcolor[HTML]{BFE5D2}\fonesd{68.2}{0.8}
  & \cellcolor[HTML]{F8DBD8}$-3.9$
  & \cellcolor[HTML]{8AD0AE}\fonesd{84.3}{0.4}
  & \cellcolor[HTML]{FBEAE9}$-4.3$
  & \cellcolor[HTML]{F9FDFB}\fonesd{57.7}{21.1}
  & \cellcolor[HTML]{E7837B}$-8.9$
  & \cellcolor[HTML]{BFE5D2}\fonesd{46.1}{3.4}
  & \cellcolor[HTML]{F5CAC6}$-5.6$
  & \cellcolor[HTML]{B2E0CA}\fonesd{76.8}{9.1}
  & \cellcolor[HTML]{FFFFFF}$+5.2$
  & \cellcolor[HTML]{67C195}\fonesd{96.4}{1.2}
  & \cellcolor[HTML]{FDF6F5}$-1.8$
  & \cellcolor[HTML]{CBEADB}\fonesd{36.7}{6.2}
  & \cellcolor[HTML]{EFACA6}$-18.3$
  & \cellcolor[HTML]{CDEBDD}\fonesd{60.9}{0.6}
  & \cellcolor[HTML]{EDA29C}$-24.7$ \\
 & \para
  & \cellcolor[HTML]{B3E0CA}\fonesd{69.9}{0.7}
  & \cellcolor[HTML]{FAE3E1}$-3.0$
  & \cellcolor[HTML]{9DD7BB}\fonesd{82.9}{0.7}
  & \cellcolor[HTML]{F9E1DE}$-5.0$
  & \cellcolor[HTML]{8DD1B0}\fonesd{69.0}{1.8}
  & \cellcolor[HTML]{FBEBEA}$+2.6$
  & \cellcolor[HTML]{ACDDC5}\fonesd{48.0}{2.7}
  & \cellcolor[HTML]{F7D6D3}$-4.3$
  & \cellcolor[HTML]{A5DAC0}\fonesd{79.3}{5.2}
  & \cellcolor[HTML]{FCF1F0}$+2.7$
  & \cellcolor[HTML]{63C092}\fonesd{96.9}{0.6}
  & \cellcolor[HTML]{FEFAFA}$-1.1$
  & \cellcolor[HTML]{B7E2CD}\fonesd{41.1}{3.2}
  & \cellcolor[HTML]{F0B2AD}$-17.4$
  & \cellcolor[HTML]{FFFFFF}\fonesd{55.3}{1.1}
  & \cellcolor[HTML]{E67C73}$-30.1$ \\
 & \vanilla
  & \cellcolor[HTML]{FFFFFF}\fonesd{59.1}{1.6}
  & \cellcolor[HTML]{E67C73}$-14.0$
  & \cellcolor[HTML]{F1F9F5}\fonesd{76.9}{0.5}
  & \cellcolor[HTML]{E98A82}$-11.7$
  & \cellcolor[HTML]{CDEBDD}\fonesd{62.2}{12.0}
  & \cellcolor[HTML]{EC9C95}$-6.2$
  & \cellcolor[HTML]{EEF8F3}\fonesd{41.4}{2.0}
  & \cellcolor[HTML]{EB958E}$-11.3$
  & \cellcolor[HTML]{E7F5EE}\fonesd{67.1}{2.6}
  & \cellcolor[HTML]{EEA7A1}$-11.3$
  & \cellcolor[HTML]{B3E0CA}\fonesd{86.3}{2.4}
  & \cellcolor[HTML]{F2B9B4}$-12.0$
  & \cellcolor[HTML]{C6E8D7}\fonesd{37.9}{2.1}
  & \cellcolor[HTML]{EC9B95}$-20.6$
  & \cellcolor[HTML]{E5F4ED}\fonesd{58.3}{0.1}
  & \cellcolor[HTML]{E98D85}$-27.7$ \\
 & \textsc{ltz-E1}
  & \cellcolor[HTML]{CCEADC}\fonesd{66.4}{2.2}
  & \cellcolor[HTML]{F2BBB7}$-7.3$
  & \cellcolor[HTML]{FFFFFF}\fonesd{75.8}{0.7}
  & \cellcolor[HTML]{E67C73}$-12.7$
  & \cellcolor[HTML]{8FD2B1}\fonesd{68.8}{2.8}
  & \cellcolor[HTML]{FDF7F6}$+3.9$
  & \cellcolor[HTML]{FFFFFF}\fonesd{39.7}{0.6}
  & \cellcolor[HTML]{E67C73}$-14.0$
  & \cellcolor[HTML]{FFFFFF}\fonesd{62.6}{3.1}
  & \cellcolor[HTML]{E67C73}$-19.3$
  & \cellcolor[HTML]{FFFFFF}\fonesd{76.3}{21.1}
  & \cellcolor[HTML]{E67C73}$-22.1$
  & \cellcolor[HTML]{E2F3EB}\fonesd{31.7}{1.6}
  & \cellcolor[HTML]{E67C73}$-25.0$
  & \cellcolor[HTML]{DDF1E7}\fonesd{59.2}{0.8}
  & \cellcolor[HTML]{EB968F}$-26.4$ \\
\midrule
\multirow{5}{*}{\base}
 & \luni
  & \cellcolor[HTML]{85CEAA}\fonesd{76.5}{0.3}
  & \cellcolor[HTML]{FDF3F2}$-1.3$
  & \cellcolor[HTML]{57BB8A}\fonesd{88.0}{0.4}
  & \cellcolor[HTML]{FFFEFE}$-2.8$
  & \cellcolor[HTML]{CEEBDD}\fonesd{62.2}{10.0}
  & \cellcolor[HTML]{F2BDB8}$-2.5$
  & \cellcolor[HTML]{68C296}\fonesd{54.8}{7.1}
  & \cellcolor[HTML]{F6CFCC}$-5.1$
  & \cellcolor[HTML]{73C69E}\fonesd{88.5}{12.5}
  & \cellcolor[HTML]{F9E0DE}$-0.6$
  & \cellcolor[HTML]{57BB8A}\fonesd{98.5}{0.6}
  & \cellcolor[HTML]{FFFFFF}$-0.3$
  & \cellcolor[HTML]{75C79F}\fonesd{55.7}{2.7}
  & \cellcolor[HTML]{FFFFFF}$-6.6$
  & \cellcolor[HTML]{96D4B6}\fonesd{67.2}{1.6}
  & \cellcolor[HTML]{F5CDC9}$-18.9$ \\
 & \diverse
  & \cellcolor[HTML]{A2D9BE}\fonesd{72.3}{0.3}
  & \cellcolor[HTML]{FAE5E3}$-2.8$
  & \cellcolor[HTML]{65C194}\fonesd{87.0}{0.3}
  & \cellcolor[HTML]{FFFFFF}$-2.7$
  & \cellcolor[HTML]{CAEADA}\fonesd{62.6}{5.0}
  & \cellcolor[HTML]{F0B2AD}$-3.7$
  & \cellcolor[HTML]{73C69E}\fonesd{53.7}{1.5}
  & \cellcolor[HTML]{F9DDDB}$-3.6$
  & \cellcolor[HTML]{57BB8A}\fonesd{93.7}{2.9}
  & \cellcolor[HTML]{FBE9E7}$+1.0$
  & \cellcolor[HTML]{64C093}\fonesd{96.8}{0.7}
  & \cellcolor[HTML]{FDF5F5}$-1.9$
  & \cellcolor[HTML]{90D2B2}\fonesd{49.7}{5.8}
  & \cellcolor[HTML]{FAE5E3}$-10.3$
  & \cellcolor[HTML]{AFDEC7}\fonesd{64.4}{0.1}
  & \cellcolor[HTML]{F2B9B4}$-21.6$ \\
 & \para
  & \cellcolor[HTML]{9ED8BB}\fonesd{73.0}{1.6}
  & \cellcolor[HTML]{FBEDEB}$-2.0$
  & \cellcolor[HTML]{67C195}\fonesd{86.9}{0.2}
  & \cellcolor[HTML]{FFFEFE}$-2.8$
  & \cellcolor[HTML]{FFFFFF}\fonesd{57.0}{17.5}
  & \cellcolor[HTML]{E67C73}$-9.7$
  & \cellcolor[HTML]{57BB8A}\fonesd{56.5}{0.7}
  & \cellcolor[HTML]{FFFFFF}$+0.1$
  & \cellcolor[HTML]{86CEAB}\fonesd{85.0}{5.9}
  & \cellcolor[HTML]{FBECEB}$+1.7$
  & \cellcolor[HTML]{59BC8B}\fonesd{98.2}{0.1}
  & \cellcolor[HTML]{FFFDFC}$-0.7$
  & \cellcolor[HTML]{80CBA6}\fonesd{53.4}{4.7}
  & \cellcolor[HTML]{FEFCFC}$-7.1$
  & \cellcolor[HTML]{CAEADA}\fonesd{61.3}{0.6}
  & \cellcolor[HTML]{EDA19B}$-24.9$ \\
 & \vanilla
  & \cellcolor[HTML]{A2D9BE}\fonesd{72.4}{1.7}
  & \cellcolor[HTML]{F5C8C4}$-5.9$
  & \cellcolor[HTML]{99D6B8}\fonesd{83.2}{0.3}
  & \cellcolor[HTML]{F5CAC7}$-6.7$
  & \cellcolor[HTML]{BEE5D2}\fonesd{63.8}{9.2}
  & \cellcolor[HTML]{EFADA8}$-4.2$
  & \cellcolor[HTML]{A8DCC2}\fonesd{48.4}{2.7}
  & \cellcolor[HTML]{F1B6B1}$-7.8$
  & \cellcolor[HTML]{7FCBA6}\fonesd{86.2}{15.0}
  & \cellcolor[HTML]{F9E2E0}$-0.3$
  & \cellcolor[HTML]{70C59B}\fonesd{95.2}{1.3}
  & \cellcolor[HTML]{FBEAE9}$-3.8$
  & \cellcolor[HTML]{B7E2CD}\fonesd{41.3}{3.4}
  & \cellcolor[HTML]{EEA6A0}$-19.1$
  & \cellcolor[HTML]{B2E0CA}\fonesd{64.0}{0.2}
  & \cellcolor[HTML]{F1B5AF}$-22.2$ \\
 & \textsc{ltz-E1}
  & \cellcolor[HTML]{ECF7F2}\fonesd{61.8}{4.0}
  & \cellcolor[HTML]{F3C2BE}$-6.5$
  & \cellcolor[HTML]{CEEBDD}\fonesd{79.4}{1.7}
  & \cellcolor[HTML]{EB9992}$-10.5$
  & \cellcolor[HTML]{84CDA9}\fonesd{70.0}{1.2}
  & \cellcolor[HTML]{FAE6E5}$+2.0$
  & \cellcolor[HTML]{BCE4D0}\fonesd{46.4}{3.1}
  & \cellcolor[HTML]{F2BBB6}$-7.2$
  & \cellcolor[HTML]{BBE3D0}\fonesd{75.2}{13.4}
  & \cellcolor[HTML]{F4C7C3}$-5.4$
  & \cellcolor[HTML]{8BD0AE}\fonesd{91.6}{1.2}
  & \cellcolor[HTML]{F7D7D4}$-7.0$
  & \cellcolor[HTML]{FFFFFF}\fonesd{25.4}{2.0}
  & \cellcolor[HTML]{E88880}$-23.4$
  & \cellcolor[HTML]{B5E1CB}\fonesd{63.7}{0.7}
  & \cellcolor[HTML]{F1B4AF}$-22.2$ \\
\midrule
\multirow{2}{*}{}
& \textsc{LuxemBERT} & \cellcolor[HTML]{CCEADB}\fonesd{66.4}{0.0} & \cellcolor[HTML]{FFFFFF}$0.0$ & \cellcolor[HTML]{B9E3CE}\fonesd{80.9}{1.5} & \cellcolor[HTML]{EEA49E}$-9.7$ & \cellcolor[HTML]{87CEAB}\fonesd{69.6}{2.3} & \cellcolor[HTML]{F4C8C4}$-1.3$ & \cellcolor[HTML]{A1D9BE}\fonesd{49.1}{1.8} & \cellcolor[HTML]{F4C3BF}$-6.3$ & \cellcolor[HTML]{8FD2B1}\fonesd{83.3}{3.6} & \cellcolor[HTML]{F1B7B2}$-8.4$ & \cellcolor[HTML]{7BCAA3}\fonesd{93.7}{0.7} & \cellcolor[HTML]{FAE3E1}$-5.0$ & \cellcolor[HTML]{57BB8A}\fonesd{62.3}{1.7} & \cellcolor[HTML]{F8D8D5}$-12.1$ & \cellcolor[HTML]{57BB8A}\fonesd{74.3}{1.5} & \cellcolor[HTML]{FFFFFF}$-11.8$ \\
& \textsc{mmBERT} & \cellcolor[HTML]{57BB8A}\fonesd{83.1}{1.1} & \cellcolor[HTML]{FAE7E6}$-2.5$ & \cellcolor[HTML]{8FD2B1}\fonesd{83.9}{0.5} & \cellcolor[HTML]{F4C6C2}$-7.1$ & \cellcolor[HTML]{57BB8A}\fonesd{74.7}{2.6} & \cellcolor[HTML]{F5CDCA}$-0.7$ & \cellcolor[HTML]{C3E7D5}\fonesd{45.7}{1.3} & \cellcolor[HTML]{F6D0CD}$-4.9$ & \cellcolor[HTML]{DDF1E7}\fonesd{68.9}{8.1} & \cellcolor[HTML]{F0B1AC}$-9.3$ & \cellcolor[HTML]{60BF90}\fonesd{97.3}{0.2} & \cellcolor[HTML]{FDF7F7}$-1.6$ & \cellcolor[HTML]{A1D9BD}\fonesd{46.1}{3.1} & \cellcolor[HTML]{EC9D97}$-20.4$ & \cellcolor[HTML]{C9E9D9}\fonesd{61.4}{0.6} & \cellcolor[HTML]{EC9D96}$-25.5$ \\
\bottomrule
\end{tabular}}
\caption{\textbf{\Fone scores for destandardised test data (\fonesd{mean}{std} over three seeds) and delta to standard test performance across tasks and models.} \rte and \id result in some positive deltas, likely due to their higher variance.}
\label{tab:results_destand}
\end{table*}

\subsection{RQ2: How does the tokeniser training data affect downstream performance and robustness?}\label{sec:RQ2}
Here, we compare the \encname models to their \vanilla counterparts, to keep the pretraining data fixed (both are trained on \original). \encname models differ from \vanilla only in tokeniser: \encname uses the tokeniser trained on \original and \vanilla uses the tokeniser trained on \union. ASO results are shown in \cref{app:RQ2}.

\vanilla-\mini and \encname-\mini perform very similarly on the standard tasks. ASO testing shows that \vanilla-\mini wins against \encname-\mini on only 1/10 tasks (\pos); all other tasks are tied. In contrast, \vanilla-\base clearly outperforms \encname-\base, winning on 6/10 tasks.

On the destandardised tests, the difference becomes clearer: \vanilla-\mini dominates \encname-\mini on 2/8 tasks (\ic, \id), losing only on \hc. \vanilla-\base dominates \encname-\base on 4/8 tasks (\hc, \ic, \ner, \tc); \encname-\base never dominates \vanilla-\base. Overall, this indicates that variation-aware tokenisation leads to more robust models.

We further analyse the differences between the tokenisers by measuring the difference in word fertility between standards and variants using our orthographic lexicon. A smaller difference in fertility indicates more equitable treatment of variants relative to standard forms. We find that the \original tokeniser has a mean fertility gap of 0.79, whereas the \union tokeniser has a gap of 0.54. This confirms that training on \union leads to more equitable treatment of variants, and provides a potential explanation for the better robustness of \vanilla compared to \encname on destandardised tasks.

\subsection{RQ3: Which encoder model is the best overall in terms of downstream performance and robustness?}\label{sec:RQ3}
\begin{figure}[htbp]
    \centering
    \includegraphics[width=\linewidth]{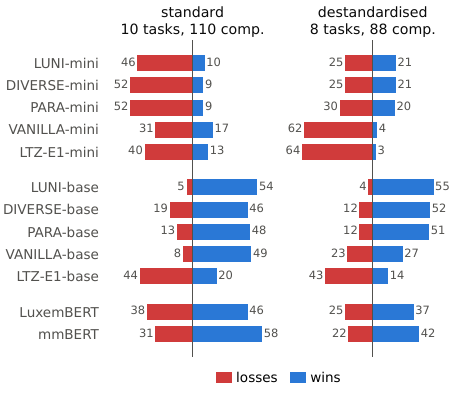}
    \caption{\textbf{ASO wins (right of respective centre line) and losses (left) for each model on standard and destandardised test data.} Inconclusive comparisons are not shown.}
    \label{fig:aso}
\end{figure}
To identify the best-performing model across standard and destandardised tasks, we compare all models. ASO wins and losses are shown in \cref{fig:aso}, detailed results in \cref{app:RQ3}.

On the standard tests, \luni-\base is the best-performing model when considering wins and losses, winning 54/110 comparisons and losing only five; \textsc{mmBERT} wins 58 but loses 31 comparisons. \luni-\base is also the best-performing model on the destandardised tests, winning 55/88 comparisons and losing only four. \luni-\base shows that a larger model capacity combined with augmented data yields the best performance for Luxembourgish.

\section{Discussion}
\luni-\base is consistently strong: 
achieving the strongest standard-variety alignment (\cref{sec:results-alignment}), and strongest task performance and robustness to variation (\cref{sec:RQ3}). This shows the effectiveness of higher model capacity coupled with our data augmentation approach.

Another key factor in robustness is tokeniser training data: since \vanilla and \encname are otherwise identical, the \vanilla models' better performance on destandardised tests can be attributed to their differing tokeniser training data. Furthermore, training the tokeniser on \union leads to a fairer tokenisation of variants than training on \original (\cref{sec:RQ2}).

When training data budget is constrained and only a limited proportion of variation can be included (e.g., in multilingual settings), \halfdiverse appears to be the best subsampling strategy, yielding better standard-variety alignment in the embedding space than \para and \vanilla (\cref{sec:results-alignment}). This is surprising, given that parallel data is often included in pretraining data for the purposes of cross-lingual alignment (cf. \citealp{NEURIPS2019_c04c19c2,anil2023palm2technicalreport}). We note that this advantage is not explained by each setting's coverage of standard forms and variants; \cref{tab:corpus-stats} shows that the \halfpara setting covers a higher percentage of variants than \halfdiverse.

The limited utility of parallel data in word-level alignment could in part be explained by our shuffling the sequence pairs rather than concatenating them. However, recent work on decoders suggests that concatenating versus shuffling parallel pairs mainly affects translation performance \cite{qorib-etal-2025-just} and that parallel data may be less important for learning shared representations than previously believed \cite{leino2026limitedutilityparalleldata}. Our results are consistent with these findings in a new setting: standard-variety alignment in encoders. 

Our method uses a lexicon to map standard lemmas to orthographic variants, which may not exist for other languages. However, such a lexicon could be constructed from data containing variation \cite{artemova-plank-2023-low, litschko-etal-2025-make, lutgen-etal-2026-subword}. Our findings for \luni show that leveraging such fortuitous data \cite{plank-2016-processing} can lead to stronger models, offering potential for low-resource, non-standard language varieties. 

Nonetheless, natural sources of non-standard data remain preferable where they exist. Sourcing a significant amount of additional non-standard data for Luxembourgish was infeasible: our corpus covers most freely available data, and even includes non-public data from RTL. Where language varieties face similar constraints, our method and insights can help augment data.

\section{Conclusion}
We conduct a controlled study of pretraining data mixtures using a data augmentation method for Luxembourgish, a low-resource language with high variation. We pretrain encoder models on varying data settings, and test them on a suite of Luxembourgish tasks, as well as destandardised test data to study their robustness to variation. Under constrained data settings, better alignment between standard forms and variants can be achieved with more diverse data, rather than parallel sentences. We also underscore the importance of training data choice at the tokeniser development stage. Our models outperform prior Luxembourgish encoders \cite{lothritz-etal-2022-luxembert, plum-etal-2026-ltzglue}, especially on destandardised test data. We release \luni (\mini and \base), the strongest resulting models and provide an in-depth case study of data augmentation strategies for modelling language varieties.

\section*{Limitations}
Due to the absence of a fully established standard in Luxembourgish, the variation space is very broad, with numerous overlapping spelling variants. Therefore, the data available in the \textit{Spellchecker.lu} dataset do not represent the full spectrum of the variation space of Luxembourgish. This dataset captures only the variants employed by users of that spellchecker.

In this work, we focus on orthographic variation in Luxembourgish. Orthographic variation describes spellings that are not part of the official orthography \cite{ZLS19}. The write-as-you-speak strategy enables writers to use different graphemes to represent the same word. These variants often reflect phonological differences since Luxembourgish has a high phoneme-grapheme correspondence. Thus, the spellchecker data also includes orthographic variants that express phonological variants in writing. 

The destandardisation process, described in \cref{sec:data-manip}, is based on the real-life spellchecker data. This process is used to destandardise the pretraining data of our models and the test data of the classification tasks to evaluate robustness. The destandardisation process is non-deterministic and does not yield the same results for each pass. Each variant is selected with a probability proportional to its relative frequency among the spellchecker variants.

We focus only on encoder models in this work, which limits generalisability to other architectures. This focus is driven by data constraints on both the training and evaluation sides. The limited pretraining data hinders training performant decoders from scratch. Because of our highly constrained data, we train for 10 epochs, which prior work suggests is a strategy that would degrade performance in decoders (cf. \citealp{NEURIPS2023_9d89448b}). Furthermore, there are few publicly available generative tasks, hampering the evaluation of Luxembourgish decoders, whereas classification benchmarks such as \textsc{ltzGLUE} enable extensive and straightforward testing of encoders.

Further, our research focuses on \textit{smaller} encoder models, motivated by the limited available training data for Luxembourgish. Our corpus of 287M tokens (\cref{tab:pretraining-counts}) already covers most freely available data for Luxembourgish, and even includes non-public data from RTL. However, this token count remains significantly smaller than the training data of similarly sized monolingual encoders like \textsc{DeBERTaV3} \cite{he2023debertav} and \textsc{ModernBERT} \cite{warner-etal-2025-smarter}, which are trained on billions or even trillions of tokens.

Finally, while our augmentation strategy could be applied to other non-standard languages, we study only Luxembourgish. This focus allows us to conduct an extensive set of experiments that would not be feasible across multiple languages given resource constraints. However, it limits the generalisability of our findings to other languages.

\section*{Ethical Considerations}
The user comments provided to us by RTL were anonymised by RTL itself before we received them. Further, no comment that was flagged by moderators was included in the pretraining data. The Web corpus is part of the Leipzig Corpora Collection \cite{goldhahn-etal-2012-building}, i.e., we did not crawl the data ourselves. Thus, we do not see any ethical concerns with our use of this data.

\section*{Acknowledgments}
FK and BP are supported by the ERC Consolidator Grant DIALECT 101043235. 
AL, AP and CP are supported by the Luxembourg National Research Fund (Project code: C22/SC/117225699).
We thank Verena Blaschke and Rob van der Goot for their feedback, Jacques Spedener for the illustration (\cref{fig:bild}), and the members of MaiNLP for useful discussions. 

\bibliography{fixed,anthology-1,anthology-2,custom}

\begin{thebibliography}{44}
\providecommand{\natexlab}[1]{#1}

\bibitem[{Aepli and Sennrich(2022)}]{aepli-sennrich-2022-improving}
No{\"e}mi Aepli and Rico Sennrich. 2022.
\newblock \href {https://doi.org/10.18653/v1/2022.findings-acl.321} {Improving zero-shot cross-lingual transfer between closely related languages by injecting character-level noise}.
\newblock In \emph{Findings of the {A}ssociation for {C}omputational {L}inguistics: {ACL} 2022}, pages 4074--4083, Dublin, Ireland. Association for Computational Linguistics.

\bibitem[{Al~Sharou et~al.(2021)Al~Sharou, Li, and Specia}]{al-sharou-etal-2021-towards}
Khetam Al~Sharou, Zhenhao Li, and Lucia Specia. 2021.
\newblock \href {https://aclanthology.org/2021.ranlp-1.7/} {Towards a better understanding of noise in natural language processing}.
\newblock In \emph{Proceedings of the International Conference on Recent Advances in Natural Language Processing ({RANLP} 2021)}, pages 53--62, Held Online. INCOMA Ltd.

\bibitem[{Anastasiou(2022)}]{anastasiou-2022-enrich4all}
Dimitra Anastasiou. 2022.
\newblock \href {https://aclanthology.org/2022.sigul-1.27/} {{ENRICH}4{ALL}: A first {L}uxembourgish {BERT} model for a multilingual chatbot}.
\newblock In \emph{Proceedings of the 1st Annual Meeting of the {ELRA}/{ISCA} Special Interest Group on Under-Resourced Languages}, pages 207--212, Marseille, France. European Language Resources Association.

\bibitem[{Anil et~al.(2023)Anil, Dai, Firat, Johnson, Lepikhin, Passos, Shakeri, Taropa, Bailey, Chen, Chu, Clark, Shafey, Huang, Meier-Hellstern, Mishra, Moreira, Omernick, Robinson, Ruder, Tay, Xiao, Xu, Zhang, Abrego, Ahn, Austin, Barham, Botha, Bradbury, Brahma, Brooks, Catasta, Cheng, Cherry, Choquette-Choo, Chowdhery, Crepy, Dave, Dehghani, Dev, Devlin, Díaz, Du, Dyer, Feinberg, Feng, Fienber, Freitag, Garcia, Gehrmann, Gonzalez, Gur-Ari, Hand, Hashemi, Hou, Howland, Hu, Hui, Hurwitz, Isard, Ittycheriah, Jagielski, Jia, Kenealy, Krikun, Kudugunta, Lan, Lee, Lee, Li, Li, Li, Li, Li, Lim, Lin, Liu, Liu, Maggioni, Mahendru, Maynez, Misra, Moussalem, Nado, Nham, Ni, Nystrom, Parrish, Pellat, Polacek, Polozov, Pope, Qiao, Reif, Richter, Riley, Ros, Roy, Saeta, Samuel, Shelby, Slone, Smilkov, So, Sohn, Tokumine, Valter, Vasudevan, Vodrahalli, Wang, Wang, Wang, Wang, Wieting, Wu, Xu, Xu, Xue, Yin, Yu, Zhang, Zheng, Zheng, Zhou, Zhou, Petrov, and Wu}]{anil2023palm2technicalreport}
Rohan Anil, Andrew~M. Dai, Orhan Firat, Melvin Johnson, Dmitry Lepikhin, Alexandre Passos, Siamak Shakeri, Emanuel Taropa, Paige Bailey, Zhifeng Chen, Eric Chu, Jonathan~H. Clark, Laurent~El Shafey, Yanping Huang, Kathy Meier-Hellstern, Gaurav Mishra, Erica Moreira, Mark Omernick, Kevin Robinson, and 109 others. 2023.
\newblock \href {https://arxiv.org/abs/2305.10403} {{P}a{LM} 2 {T}echnical {R}eport}.
\newblock \emph{Preprint}, arXiv:2305.10403.

\bibitem[{Artemova and Plank(2023)}]{artemova-plank-2023-low}
Ekaterina Artemova and Barbara Plank. 2023.
\newblock \href {https://aclanthology.org/2023.nodalida-1.39/} {Low-resource bilingual dialect lexicon induction with large language models}.
\newblock In \emph{Proceedings of the 24th {N}ordic Conference on Computational Linguistics ({N}o{D}a{L}i{D}a)}, pages 371--385, T{\'o}rshavn, Faroe Islands. University of Tartu Library.

\bibitem[{Bafna et~al.(2025)Bafna, Chang, Robinson, Mortensen, Murray, Yarowsky, and Sirin}]{bafna-etal-2025-dialup-fix}
Niyati Bafna, Emily Chang, Nathaniel~Romney Robinson, David~R. Mortensen, Kenton Murray, David Yarowsky, and Hale Sirin. 2025.
\newblock \href {https://doi.org/10.18653/v1/2025.acl-long.989} {{D}ial{U}p! modeling the language continuum by adapting models to dialects and dialects to models}.
\newblock In \emph{Proceedings of the 63rd Annual Meeting of the {A}ssociation for {C}omputational {L}inguistics (Volume 1: Long Papers)}, pages 20188--20233, Vienna, Austria. Association for Computational Linguistics.

\bibitem[{Bernardy(2022)}]{bernardy2022}
Laura Bernardy. 2022.
\newblock {A} {L}uxembourgish {GPT}-2 {A}pproach {B}ased on {T}ransfer {L}earning.
\newblock Master's thesis, University of Trier.

\bibitem[{Black et~al.(2022)Black, Biderman, Hallahan, Anthony, Gao, Golding, He, Leahy, McDonell, Phang, Pieler, Prashanth, Purohit, Reynolds, Tow, Wang, and Weinbach}]{black-etal-2022-gpt}
Sidney Black, Stella Biderman, Eric Hallahan, Quentin Anthony, Leo Gao, Laurence Golding, Horace He, Connor Leahy, Kyle McDonell, Jason Phang, Michael Pieler, Usvsn~Sai Prashanth, Shivanshu Purohit, Laria Reynolds, Jonathan Tow, Ben Wang, and Samuel Weinbach. 2022.
\newblock \href {https://doi.org/10.18653/v1/2022.bigscience-1.9} {{GPT}-{N}eo{X}-20{B}: An open-source autoregressive language model}.
\newblock In \emph{Proceedings of {B}ig{S}cience Episode {\#}5 -- Workshop on Challenges {\&} Perspectives in Creating Large Language Models}, pages 95--136, virtual+Dublin. Association for Computational Linguistics.

\bibitem[{Blaschke et~al.(2025)Blaschke, K{\"o}rner, and Plank}]{blaschke-etal-2025-add}
Verena Blaschke, Felicia K{\"o}rner, and Barbara Plank. 2025.
\newblock \href {https://aclanthology.org/2025.vardial-1.14/} {Add noise, tasks, or layers? {M}ai{NLP} at the {V}ar{D}ial 2025 shared task on {N}orwegian dialectal slot and intent detection}.
\newblock In \emph{Proceedings of the 12th Workshop on {NLP} for Similar Languages, Varieties and Dialects}, pages 182--199, Abu Dhabi, UAE. Association for Computational Linguistics.

\bibitem[{Blaschke et~al.(2023)Blaschke, Sch{\"u}tze, and Plank}]{blaschke-etal-2023-manipulating-fix}
Verena Blaschke, Hinrich Sch{\"u}tze, and Barbara Plank. 2023.
\newblock \href {https://doi.org/10.18653/v1/2023.vardial-1.5} {Does manipulating tokenization aid cross-lingual transfer? {A} study on {POS} tagging for non-standardized languages}.
\newblock In \emph{Tenth Workshop on {NLP} for Similar Languages, Varieties and Dialects ({V}ar{D}ial 2023)}, pages 40--54, Dubrovnik, Croatia. Association for Computational Linguistics.

\bibitem[{Conneau and Lample(2019)}]{NEURIPS2019_c04c19c2}
Alexis Conneau and Guillaume Lample. 2019.
\newblock \href {https://proceedings.neurips.cc/paper_files/paper/2019/file/c04c19c2c2474dbf5f7ac4372c5b9af1-Paper.pdf} {Cross-lingual language model pretraining}.
\newblock In \emph{Advances in Neural Information Processing Systems}, volume~32. Curran Associates, Inc.

\bibitem[{del Barrio et~al.(2018)del Barrio, Cuesta-Albertos, and Matr{\'a}n}]{del2018optimal}
Eustasio del Barrio, Juan~A. Cuesta-Albertos, and Carlos Matr{\'a}n. 2018.
\newblock \href {https://doi.org/10.1007/978-3-319-73848-2_3} {An optimal transportation approach for assessing almost stochastic order}.
\newblock In Eduardo Gil, Eva Gil, Juan Gil, and Mar{\'i}a~{\'A}ngeles Gil, editors, \emph{The Mathematics of the Uncertain: A Tribute to Pedro Gil}, pages 33--44. Springer International Publishing.

\bibitem[{Devlin et~al.(2019)Devlin, Chang, Lee, and Toutanova}]{devlin-etal-2019-bert}
Jacob Devlin, Ming-Wei Chang, Kenton Lee, and Kristina Toutanova. 2019.
\newblock \href {https://doi.org/10.18653/v1/N19-1423} {{BERT}: Pre-training of deep bidirectional transformers for language understanding}.
\newblock In \emph{Proceedings of the 2019 Conference of the {N}orth {A}merican Chapter of the {A}ssociation for {C}omputational {L}inguistics: Human Language Technologies, Volume 1 (Long and Short Papers)}, pages 4171--4186, Minneapolis, Minnesota. Association for Computational Linguistics.

\bibitem[{Dror et~al.(2019)Dror, Shlomov, and Reichart}]{dror-etal-2019-deep-fix}
Rotem Dror, Segev Shlomov, and Roi Reichart. 2019.
\newblock \href {https://doi.org/10.18653/v1/P19-1266} {Deep dominance -- how to properly compare deep neural models}.
\newblock In \emph{Proceedings of the 57th Annual Meeting of the {A}ssociation for {C}omputational {L}inguistics}, pages 2773--2785, Florence, Italy. Association for Computational Linguistics.

\bibitem[{Espa{\~n}a-Bonet et~al.(2024)Espa{\~n}a-Bonet, Bhatt, Dutta~Chowdhury, and Barr{\'o}n-Cede{\~n}o}]{espana-bonet-etal-2024-elote-fix}
Cristina Espa{\~n}a-Bonet, Ankur Bhatt, Koel Dutta~Chowdhury, and Alberto Barr{\'o}n-Cede{\~n}o. 2024.
\newblock \href {https://doi.org/10.18653/v1/2024.vardial-1.5} {When elote, choclo and mazorca are not the same. {I}somorphism-based perspective to the {S}panish varieties divergences}.
\newblock In \emph{Proceedings of the Eleventh Workshop on {NLP} for Similar Languages, Varieties, and Dialects ({V}ar{D}ial 2024)}, pages 56--77, Mexico City, Mexico. Association for Computational Linguistics.

\bibitem[{Gilles(1999)}]{Gilles1999}
Peter Gilles. 1999.
\newblock \href {https://doi.org/doi:10.1515/9783110935066} {\emph{{D}ialektausgleich im L\"{e}tzebuergeschen: {Z}ur phonetisch-phonologischen {F}okussierung einer {N}ationalsprache}}.
\newblock Max Niemeyer Verlag.

\bibitem[{Gilles(2023)}]{gilles_lux_2023}
Peter Gilles. 2023.
\newblock \href {https://doi.org/10.1093/acrefore/9780199384655.013.943} {Luxembourgish}.
\newblock In Mark Aronoff, editor, \emph{Oxford Research Encyclopedia of Linguistics}. Oxford University Press.

\bibitem[{Goldhahn et~al.(2012)Goldhahn, Eckart, and Quasthoff}]{goldhahn-etal-2012-building}
Dirk Goldhahn, Thomas Eckart, and Uwe Quasthoff. 2012.
\newblock \href {https://aclanthology.org/L12-1154/} {Building large monolingual dictionaries at the {L}eipzig corpora collection: From 100 to 200 languages}.
\newblock In \emph{Proceedings of the Eighth International Conference on Language Resources and Evaluation ({LREC}'12)}, pages 759--765, Istanbul, Turkey. European Language Resources Association (ELRA).

\bibitem[{He et~al.(2023)He, Gao, and Chen}]{he2023debertav}
Pengcheng He, Jianfeng Gao, and Weizhu Chen. 2023.
\newblock \href {https://openreview.net/forum?id=sE7-XhLxHA} {{D}e{BERT}a{V}3: Improving {D}e{BERT}a using {ELECTRA}-style pre-training with gradient-disentangled embedding sharing}.
\newblock In \emph{The Eleventh International Conference on Learning Representations}.

\bibitem[{Hopton and Aepli(2024)}]{hopton-aepli-2024-modeling}
Zachary~William Hopton and No{\"e}mi Aepli. 2024.
\newblock \href {https://doi.org/10.18653/v1/2024.vardial-1.6} {Modeling orthographic variation in {O}ccitan{'}s dialects}.
\newblock In \emph{Proceedings of the Eleventh Workshop on {NLP} for Similar Languages, Varieties, and Dialects ({V}ar{D}ial 2024)}, pages 78--88, Mexico City, Mexico. Association for Computational Linguistics.

\bibitem[{Kloss(1967)}]{kloss1967abstand}
Heinz Kloss. 1967.
\newblock {{A}bstand {L}anguages and {A}usbau {L}anguages}.
\newblock \emph{Anthropological Linguistics}, 9(7):29--41.

\bibitem[{Lehmann(1955)}]{Lehmann1955OrderedFO}
Erich~Leo Lehmann. 1955.
\newblock \href {https://api.semanticscholar.org/CorpusID:122269806} {Ordered families of distributions}.
\newblock \emph{Annals of Mathematical Statistics}, 26:757--777.

\bibitem[{Leino and Tiedemann(2026)}]{leino2026limitedutilityparalleldata}
Julius Leino and Jörg Tiedemann. 2026.
\newblock \href {https://arxiv.org/abs/2603.29026} {On the limited utility of parallel data for learning shared multilingual representations}.
\newblock \emph{Preprint}, arXiv:2603.29026.

\bibitem[{Lin et~al.(2024)Lin, Scholman, Saeed, and Demberg}]{lin-etal-2024-modeling}
Pin-Jie Lin, Merel Scholman, Muhammed Saeed, and Vera Demberg. 2024.
\newblock \href {https://aclanthology.org/2024.lrec-main.1006/} {Modeling orthographic variation improves {NLP} performance for {N}igerian {P}idgin}.
\newblock In \emph{Proceedings of the 2024 Joint International Conference on Computational Linguistics, Language Resources and Evaluation ({LREC}-{COLING} 2024)}, pages 11510--11522, Torino, Italia. ELRA and ICCL.

\bibitem[{Litschko et~al.(2025)Litschko, Blaschke, Burkhardt, Plank, and Frassinelli}]{litschko-etal-2025-make}
Robert Litschko, Verena Blaschke, Diana Burkhardt, Barbara Plank, and Diego Frassinelli. 2025.
\newblock \href {https://doi.org/10.18653/v1/2025.findings-emnlp.762} {Make every letter count: Building dialect variation dictionaries from monolingual corpora}.
\newblock In \emph{Findings of the {A}ssociation for {C}omputational {L}inguistics: {EMNLP} 2025}, pages 14157--14174, Suzhou, China. Association for Computational Linguistics.

\bibitem[{Lothritz et~al.(2022)Lothritz, Lebichot, Allix, Veiber, Bissyande, Klein, Boytsov, Lefebvre, and Goujon}]{lothritz-etal-2022-luxembert}
Cedric Lothritz, Bertrand Lebichot, Kevin Allix, Lisa Veiber, Tegawende Bissyande, Jacques Klein, Andrey Boytsov, Cl{\'e}ment Lefebvre, and Anne Goujon. 2022.
\newblock \href {https://aclanthology.org/2022.lrec-1.543/} {{L}uxem{BERT}: Simple and practical data augmentation in language model pre-training for {L}uxembourgish}.
\newblock In \emph{Proceedings of the Thirteenth Language Resources and Evaluation Conference}, pages 5080--5089, Marseille, France. European Language Resources Association.

\bibitem[{Lutgen et~al.(2026{\natexlab{a}})Lutgen, Plum, Blaschke, Plank, and Purschke}]{lutgen-etal-2026-variation}
Anne-Marie Lutgen, Alistair Plum, Verena Blaschke, Barbara Plank, and Christoph Purschke. 2026{\natexlab{a}}.
\newblock \href {https://doi.org/10.63317/3v3vhacxgfex} {Variation is the norm: Embracing sociolinguistics in {NLP}}.
\newblock In \emph{Proceedings of the Fifteenth Language Resources and Evaluation Conference}, pages 11332--11344, Palma de Mallorca, Spain. ELRA Language Resource Association.

\bibitem[{Lutgen et~al.(2026{\natexlab{b}})Lutgen, Plum, and Purschke}]{lutgen-etal-2026-subword}
Anne-Marie Lutgen, Alistair Plum, and Christoph Purschke. 2026{\natexlab{b}}.
\newblock \href {https://doi.org/10.18653/v1/2026.vardial-1.9} {A subword embedding approach for variation detection in {L}uxembourgish user comments}.
\newblock In \emph{Proceedings of the 13th Workshop on {NLP} for Similar Languages, Varieties and Dialects}, pages 113--122, Rabat, Morocco. Association for Computational Linguistics.

\bibitem[{Lutgen et~al.(2025)Lutgen, Plum, Purschke, and Plank}]{lutgen-etal-2025-neural}
Anne-Marie Lutgen, Alistair Plum, Christoph Purschke, and Barbara Plank. 2025.
\newblock \href {https://aclanthology.org/2025.vardial-1.9/} {Neural text normalization for {L}uxembourgish using real-life variation data}.
\newblock In \emph{Proceedings of the 12th Workshop on {NLP} for Similar Languages, Varieties and Dialects}, pages 115--127, Abu Dhabi, UAE. Association for Computational Linguistics.

\bibitem[{Marone et~al.(2026)Marone, Weller, Fleshman, Yang, Lawrie, and Van~Durme}]{marone2025mmbertmodernmultilingualencoder}
Marc Marone, Orion Weller, William Fleshman, Eugene Yang, Dawn Lawrie, and Benjamin Van~Durme. 2026.
\newblock \href {https://proceedings.mlr.press/v306/marone26a.html} {mm{BERT}: A modern multilingual encoder with annealed language learning}.
\newblock In \emph{Proceedings of the 43rd International Conference on Machine Learning}, volume 306 of \emph{Proceedings of Machine Learning Research}, pages 86768--86783. PMLR.

\bibitem[{Muennighoff et~al.(2023)Muennighoff, Rush, Barak, Le~Scao, Tazi, Piktus, Pyysalo, Wolf, and Raffel}]{NEURIPS2023_9d89448b}
Niklas Muennighoff, Alexander Rush, Boaz Barak, Teven Le~Scao, Nouamane Tazi, Aleksandra Piktus, Sampo Pyysalo, Thomas Wolf, and Colin Raffel. 2023.
\newblock \href {https://doi.org/10.52202/075280-2191} {Scaling data-constrained language models}.
\newblock In \emph{Advances in Neural Information Processing Systems}, volume~36, pages 50358--50376. Curran Associates, Inc.

\bibitem[{Nguyen et~al.(2021)Nguyen, Rosseel, and Grieve}]{nguyen-etal-2021-learning}
Dong Nguyen, Laura Rosseel, and Jack Grieve. 2021.
\newblock \href {https://doi.org/10.18653/v1/2021.naacl-main.50} {On learning and representing social meaning in {NLP}: a sociolinguistic perspective}.
\newblock In \emph{Proceedings of the 2021 Conference of the {N}orth {A}merican Chapter of the {A}ssociation for {C}omputational {L}inguistics: Human Language Technologies}, pages 603--612, Online. Association for Computational Linguistics.

\bibitem[{Plank(2016)}]{plank-2016-processing}
Barbara Plank. 2016.
\newblock \href {https://aclanthology.org/W16-3901/} {Processing non-canonical or noisy text: fortuitous data to the rescue}.
\newblock In \emph{Proceedings of the 2nd Workshop on Noisy User-generated Text ({WNUT})}, page~1, Osaka, Japan. The COLING 2016 Organizing Committee.

\bibitem[{Plum et~al.(2026{\natexlab{a}})Plum, Bernardy, and Ranasinghe}]{plum-etal-2026-llms-fix}
Alistair Plum, Laura~Maria Bernardy, and Tharindu Ranasinghe. 2026{\natexlab{a}}.
\newblock \href {https://doi.org/10.63317/2s4piwjugsds} {Do {LLM}s judge distantly supervised named entity labels well? {C}onstructing the {J}udge{WEL} dataset}.
\newblock In \emph{Proceedings of the Fifteenth Language Resources and Evaluation Conference}, pages 7707--7718, Palma de Mallorca, Spain. ELRA Language Resource Association.

\bibitem[{Plum et~al.(2024)Plum, D{\"o}hmer, Milano, Lutgen, and Purschke}]{plum-etal-2024-luxbank-fix}
Alistair Plum, Caroline D{\"o}hmer, Emilia Milano, Anne-Marie Lutgen, and Christoph Purschke. 2024.
\newblock \href {https://aclanthology.org/2024.tlt-1.4/} {{L}ux{B}ank: The first {U}niversal {D}ependency treebank for {L}uxembourgish}.
\newblock In \emph{Proceedings of the 22nd Workshop on Treebanks and Linguistic Theories ({TLT} 2024)}, pages 30--39, Hamburg, Germany. Association for Computational Linguistics.

\bibitem[{Plum et~al.(2026{\natexlab{b}})Plum, K{\"o}rner, Lutgen, Bernardy, Philippy, Milano, Rehlinger, Lothritz, Ranasinghe, Plank, and Purschke}]{plum-etal-2026-ltzglue}
Alistair Plum, Felicia K{\"o}rner, Anne-Marie Lutgen, Laura Bernardy, Fred Philippy, Emilia Milano, Nils Rehlinger, Cedric Lothritz, Tharindu Ranasinghe, Barbara Plank, and Christoph Purschke. 2026{\natexlab{b}}.
\newblock \href {https://doi.org/10.18653/v1/2026.findings-acl.476} {ltz{GLUE}: {L}uxembourgish general language understanding evaluation}.
\newblock In \emph{Findings of the {A}ssociation for {C}omputational {L}inguistics: {ACL} 2026}, pages 9791--9807, San Diego, California, United States. Association for Computational Linguistics.

\bibitem[{Plum et~al.(2025)Plum, Ranasinghe, and Purschke}]{plum-etal-2025-text}
Alistair Plum, Tharindu Ranasinghe, and Christoph Purschke. 2025.
\newblock \href {https://aclanthology.org/2025.vardial-1.7/} {Text generation models for {L}uxembourgish with limited data: A balanced multilingual strategy}.
\newblock In \emph{Proceedings of the 12th Workshop on {NLP} for Similar Languages, Varieties and Dialects}, pages 93--104, Abu Dhabi, UAE. Association for Computational Linguistics.

\bibitem[{Purschke(2020)}]{purschke2020attitudes}
Christoph Purschke. 2020.
\newblock \href {https://doi.org/10.3389/frai.2020.536086} {{A}ttitudes toward multilingualism in {L}uxembourg. {A} comparative analysis of online news comments and crowdsourced questionnaire data}.
\newblock \emph{Frontiers in Artificial Intelligence}, 3.

\bibitem[{Qorib et~al.(2025)Qorib, Li, and Ng}]{qorib-etal-2025-just}
Muhammad~Reza Qorib, Junyi Li, and Hwee~Tou Ng. 2025.
\newblock \href {https://doi.org/10.18653/v1/2025.acl-long.1602} {Just go parallel: Improving the multilingual capabilities of large language models}.
\newblock In \emph{Proceedings of the 63rd Annual Meeting of the {A}ssociation for {C}omputational {L}inguistics (Volume 1: Long Papers)}, pages 33411--33424, Vienna, Austria. Association for Computational Linguistics.

\bibitem[{Ulmer et~al.(2022)Ulmer, Hardmeier, and Frellsen}]{ulmer2022deep}
Dennis Ulmer, Christian Hardmeier, and Jes Frellsen. 2022.
\newblock \href {https://arxiv.org/abs/2204.06815} {deep-significance -- easy and meaningful statistical significance testing in the age of neural networks}.
\newblock \emph{Preprint}, arXiv:2204.06815.

\bibitem[{van~der Goot et~al.(2021)van~der Goot, Sharaf, Imankulova, {\"U}st{\"u}n, Stepanovi{\'c}, Ramponi, Khairunnisa, Komachi, and Plank}]{van-der-goot-etal-2021-masked}
Rob van~der Goot, Ibrahim Sharaf, Aizhan Imankulova, Ahmet {\"U}st{\"u}n, Marija Stepanovi{\'c}, Alan Ramponi, Siti~Oryza Khairunnisa, Mamoru Komachi, and Barbara Plank. 2021.
\newblock \href {https://doi.org/10.18653/v1/2021.naacl-main.197} {From masked language modeling to translation: Non-{E}nglish auxiliary tasks improve zero-shot spoken language understanding}.
\newblock In \emph{Proceedings of the 2021 Conference of the {N}orth {A}merican Chapter of the {A}ssociation for {C}omputational {L}inguistics: Human Language Technologies}, pages 2479--2497, Online. Association for Computational Linguistics.

\bibitem[{Warner et~al.(2025)Warner, Chaffin, Clavi{\'e}, Weller, Hallstr{\"o}m, Taghadouini, Gallagher, Biswas, Ladhak, Aarsen, Adams, Howard, and Poli}]{warner-etal-2025-smarter}
Benjamin Warner, Antoine Chaffin, Benjamin Clavi{\'e}, Orion Weller, Oskar Hallstr{\"o}m, Said Taghadouini, Alexis Gallagher, Raja Biswas, Faisal Ladhak, Tom Aarsen, Griffin~Thomas Adams, Jeremy Howard, and Iacopo Poli. 2025.
\newblock \href {https://doi.org/10.18653/v1/2025.acl-long.127} {Smarter, better, faster, longer: A modern bidirectional encoder for fast, memory efficient, and long context finetuning and inference}.
\newblock In \emph{Proceedings of the 63rd Annual Meeting of the {A}ssociation for {C}omputational {L}inguistics (Volume 1: Long Papers)}, pages 2526--2547, Vienna, Austria. Association for Computational Linguistics.

\bibitem[{Weller et~al.(2026)Weller, Ricci, Marone, Chaffin, Lawrie, and Durme}]{weller2025seqvsseqopen}
Orion Weller, Kathryn Ricci, Marc Marone, Antoine Chaffin, Dawn Lawrie, and Benjamin~Van Durme. 2026.
\newblock \href {https://openreview.net/forum?id=z5Mn8Rxi3l} {{S}eq vs {S}eq: An open suite of paired encoders and decoders}.
\newblock In \emph{The Fourteenth International Conference on Learning Representations}.

\bibitem[{{Zenter fir d'L{\"e}tzebuerger Sprooch}(2019)}]{ZLS19}
{Zenter fir d'L{\"e}tzebuerger Sprooch}, editor. 2019.
\newblock \emph{{D'L{\"e}tzebuerger Orthografie}}.
\newblock Zenter fir d'L{\"e}tzebuerger Sprooch, Stroossen.

\end{thebibliography}
\appendix
\crefalias{section}{appendix}
\begin{table}[ht]
\centering
\small
\begin{tabular}{@{}p{0.5\columnwidth}r@{}}
\toprule
\textbf{Parameter} & \textbf{Value} \\
\midrule
Vocabulary Size & 50,368 \\
Max Sequence Length & 1024 \\
Tokeniser Arch. & GPTNeoXTokenizerFast \\
Attention Layer & RoPE \\
Attention Dropout & 0.0 \\
Attention Output Bias & false \\
Attention Output Dropout & 0.1 \\
Attention QKV Bias & false \\
Transformer Layer & prenorm \\
Embedding Dropout & 0.0 \\
Embedding Norm & true \\
Final Norm & true \\
Skip First PreNorm & true \\
Embedding Layer & sans\_pos \\
MLP Dropout & 0.0 \\
MLP Input Bias & false \\
MLP Layer Type & GLU \\
MLP Output Bias & false \\
MLM Probability & 0.3 \\
Normalisation & LayerNorm \\
Norm Epsilon & 1e-5 \\
Norm Bias & false \\
Hidden Activation & GELU \\
Head Pred Activation & GELU \\
Activation Function & GELU \\
Padding & unpadded \\
Rotary Embedding Base & 10,000.0 \\
Rotary Embedding Interleaved & false \\
Allow Embedding Resizing & true \\
Sliding Window & 128 \\
Global Attn. Every N Layers & 3 \\
Unpad Embeddings & true \\
Masked Prediction & true \\
\bottomrule
\end{tabular}
\caption{Common pretraining configuration parameters across both model sizes (\mini and \base).}
\label{tab:pretraining-config}
\end{table}

\begin{table}
\centering
\begin{tabular}{lcc}
\toprule
\textbf{Parameter} & \textbf{\mini} & \textbf{\base} \\
\midrule
Layers & 19 & 22 \\
Hidden Size & 512 & 768 \\
Intermediate Size & 768 & 1152 \\
Attention Heads & 8 & 12 \\
Learning Rate & 3e-3 & 8e-4\\
Weight Decay & 3e-4 & 1e-5 \\
\bottomrule
\end{tabular}
\caption{Differing pretraining configuration parameters across both model sizes (\mini and \base).}
\label{tab:pretraining-config-diff}
\end{table}

\section{Model Architecture}\label{app:arch}
We use the Ettin recipe \cite{weller2025seqvsseqopen}, which is based on \textsc{ModernBERT} \cite{warner-etal-2025-smarter}, for training hyperparameters and model architecture. We train two sizes of encoder models, ``mini'' and ``base'', where mini has 42M non-embedding parameters and base has 110M. We show common pretraining configuration parameters in \cref{tab:pretraining-config}, and differing parameters in \cref{tab:pretraining-config-diff}.

\paragraph{Training Details}
Due to our small pretraining sets, we train each model for 10 epochs, following \citet{plum-etal-2026-ltzglue}. We use a Warmup-Stable-Decay (WSD) schedule, following \textsc{ModernBERT} \cite{warner-etal-2025-smarter} and Ettin \cite{weller2025seqvsseqopen}. However, since we train for 10 epochs, we use a warmup and decay phase of 500 batches, following \citet{plum-etal-2026-ltzglue}. We use StableAdamW as our optimiser, again following \textsc{ModernBERT} \cite{warner-etal-2025-smarter} and Ettin \cite{weller2025seqvsseqopen}; see \cref{tab:pretraining-config-diff} for learning rate and weight decay settings.

\paragraph{Computational Resources}
We use a 20GB MIG partition of an NVIDIA A100-SXM4-80GB to pretrain each model, taking around 30 hours for models trained on the smaller data settings (\halfpara, \halfdiverse, and \original) and around 64 hours for models trained on \union.

\section{Destandardisation}
In the following, we illustrate three example sentences that are destandardised. Each example includes the original LOD sentence, the destandardised version and the English translation. Each difference is marked in bold. 
\ex
\begingl
\gla D\textbf{éi} Bl\textbf{u}s pa\textbf{ss}t gu\textbf{tt} b\textbf{ei} d\textbf{e}ng \textbf{Ae}n.//
\glb D\textbf{ie} Bl\textbf{uu}s pa\textbf{s}t gu\textbf{dd} b\textbf{ai} d\textbf{é}ng \textbf{Aae}n.//
\glft `This blouse goes well with your eyes.'//
\endgl
\xe
\ex
\begingl
\gla \textbf{Ei}st Ap\textbf{p}art\textbf{e}ment a\textbf{s}s \textbf{u}m zwielefte \textbf{S}tack.//
\glb \textbf{Äi}st Apartment a\textbf{s} \textbf{o}m zwielefte \textbf{s}tack.//
\glft `Our apartment is on the twelfth floor.'//
\endgl
\xe
\ex
\begingl
\gla D' D\textbf{ie}r a\textbf{ss} zweefach ges\textbf{é}chert.//
\glb D' D\textbf{iie}r a\textbf{s} zweefach ges\textbf{e}chert.//
\glft `The door is doubly secured.'//
\endgl
\xe

\section{WER and CER Scores for Datasets}\label{app:wer_cer}
\begin{table}[htbp]
\centering
\small
\begin{tabular}{lrr}
\toprule
\textbf{Source} & \textbf{WER} & \textbf{CER} \\
\midrule
\midrule
Wikipedia & 69.06 & 12.63 \\
LOD & 83.89 & 16.80 \\
Chamber & 80.80 & 14.88 \\
RTL News & 76.26 & 14.44 \\
RTL Radio & 75.38 & 14.51 \\
Web & 78.57 & 14.68 \\
Podcasts & 77.06 & 15.71 \\
\bottomrule
\end{tabular}
\caption{WER and CER for destandardised data.}
\label{tab:wer-cer}
\end{table}

\cref{tab:wer-cer} reports the word error rate (WER) and character error rate (CER) per data source of the destandardised data relative to the standard data.

\section{Tasks}\label{app:task-desc}
\paragraph{Intent Classification (\ic)} aims to detect the intent or purpose of a text. It is a multi-class classification task introduced by \citet{lothritz-etal-2022-luxembert}, built on a Banking Client Support Dataset.
\paragraph{Topic Classification (\tc)} is a multi-class classification task to assign RTL news articles to one of five categories: \textsc{sports}, \textsc{culture}, \textsc{technology}, \textsc{business}, or \textsc{animals} \cite{plum-etal-2026-ltzglue}.
\paragraph{Headline Acceptability (\hc)} is a binary classification task of determining whether a headline corresponds to a given article body \cite{plum-etal-2026-ltzglue}.
\paragraph{Part-of-Speech Tagging (\pos)} is a word classification task that assigns each token a word class. The dataset was generated with the spaCy pipeline and manually checked by an annotator \cite{lothritz-etal-2022-luxembert}.
\paragraph{Named Entity Recognition (\ner)} is based on the \textsc{JudgeWEL} dataset by \citet{plum-etal-2026-llms-fix} which is automatically derived from Wikipedia and Wikidata and annotated in BIO format across five entity types \cite{plum-etal-2026-ltzglue}.
\paragraph{Sentiment Analysis (SA)} is defined as a three-class classification task with labels \textit{positive}, \textit{negative}, and \textit{neutral}, using RTL texts from the \textit{commentary} and \textit{letter-to-the-editor} sections \cite{plum-etal-2026-ltzglue}.
\paragraph{Linguistic Acceptability (LA)} is derived from LOD, and supports binary (\lab) and multi-class (\lam) linguistic acceptability classification. It includes four types of linguistic perturbations and corresponding dataset splits \cite{plum-etal-2026-ltzglue}.
\paragraph{Intent Detection (\id)} is based on the English xSID test and validation sets \cite{van-der-goot-etal-2021-masked}, translated into Luxembourgish by native speakers \cite{plum-etal-2026-ltzglue}. 
\paragraph{Recognising Textual Entailment (\rte)} is a classic NLU task featured in the original GLUE benchmark. Given a pair of texts A and B, the task consists of determining whether A entails B. More information on the translation process is provided by \citet{plum-etal-2026-ltzglue}.

We follow \citet{plum-etal-2026-ltzglue}'s implementation for fine-tuning and evaluation, and report binary \Fone for \hc and \rte, macro \Fone for \lab, \lam, \sa, \id, and \tc, and micro \Fone for \ner. We use micro \Fone for \pos and macro \Fone for \ic.

\section{Hyperparameter Sweeps}\label{app:sweeps}
\begin{table*}[t]
\centering
\begin{tabular}{lccccc}
\toprule
\textbf{Task} & \textbf{Batch Size} & \textbf{Learning Rate} & \textbf{Num Epochs} & \textbf{Warmup Ratio} & \textbf{Weight Decay} \\
\midrule
\hc & 8 & \{3e-5, 8e-5, 1e-4\} & \{5, 7\} & 0.1 & \{0, 0.01\} \\
\ic & 8 & \{8e-5, 1e-4\} & \{5, 7\} & \{0, 0.1\} & \{0, 0.01\} \\
\id & 8 & \{8e-5, 1e-4\} & \{5, 7\} & \{0, 0.1\} & \{0, 0.01\} \\
\lab & \{8, 16\} & \{8e-5, 1e-4\} & \{5, 7\} & \{0, 0.1\} & \{0, 0.01\} \\
\lam & 8 & \{8e-5, 1e-4\} & \{5, 7\} & \{0, 0.1\} & \{0.01, 0.02\} \\
\ner & 8 & \{8e-5, 1e-4\} & \{5, 7\} & \{0, 0.1\} & \{0, 0.01\} \\
\pos & 8 & \{8e-5, 1e-4\} & \{5, 7\} & \{0, 0.1\} & \{0, 0.01\} \\
\rte & \{8, 16\} & \{5e-5, 8e-5, 1e-4\} & \{5, 7\} & 0.1 & 0.01 \\
\sa & \{8, 16\} & \{8e-5, 1e-4\} & \{5, 7\} & \{0, 0.1\} & \{0, 0.01\} \\
\tc & \{8, 16\} & \{8e-5, 1e-4\} & \{5, 7\} & \{0, 0.1\} & 0.01\\ 
\bottomrule
\end{tabular}
\caption{Sweep ranges for the different tasks.}
\label{tab:sweep-ranges}
\end{table*}

\begin{table*}[ht]
\centering
\small
\begin{tabular}{llrrrrr}
\toprule
\textbf{Task} & \textbf{Model} & \multicolumn{1}{l}{\textbf{Batch Size}} & \multicolumn{1}{l}{\textbf{Learning Rate}} & \multicolumn{1}{l}{\textbf{Num Epochs}} & \multicolumn{1}{l}{\textbf{Warmup Ratio}} & \multicolumn{1}{l}{\textbf{Weight Decay}} \\
\midrule
\hc & \luni-\mini & 8 & 1e-4 & 5 & 0.1 & 0.01 \\
\hc & \diverse-\mini & 8 & 1e-4 & 7 & 0.1 & 0 \\
\hc & \para-\mini & 8 & 1e-4 & 7 & 0.1 & 0.01 \\
\hc & \vanilla-\mini & 8 & 8e-5 & 7 & 0.1 & 0.01 \\
\midrule
\hc & \luni-\base & 8 & 8e-5 & 7 & 0.1 & 0 \\
\hc & \diverse-\base & 8 & 1e-4 & 7 & 0.1 & 0.01 \\
\hc & \para-\base & 8 & 1e-4 & 7 & 0.1 & 0 \\
\hc & \vanilla-\base & 8 & 8e-5 & 7 & 0.1 & 0 \\
\midrule
\lab & \luni-\mini & 8 & 1e-4 & 7 & 0.1 & 0.01 \\
\lab & \diverse-\mini & 16 & 1e-4 & 5 & 0.1 & 0 \\
\lab & \para-\mini & 8 & 1e-4 & 7 & 0.1 & 0 \\
\lab & \vanilla-\mini & 16 & 1e-4 & 7 & 0 & 0.01 \\
\midrule
\lab & \luni-\base & 16 & 8e-5 & 5 & 0.1 & 0.01 \\
\lab & \diverse-\base & 16 & 1e-4 & 5 & 0 & 0 \\
\lab & \para-\base & 16 & 8e-5 & 7 & 0.1 & 0.01 \\
\lab & \vanilla-\base & 16 & 8e-5 & 5 & 0.1 & 0 \\
\midrule
\lam & \luni-\mini & 8 & 1e-4 & 7 & 0.1 & 0.01 \\
\lam & \diverse-\mini & 8 & 1e-4 & 5 & 0.1 & 0.02 \\
\lam & \para-\mini & 8 & 1e-4 & 7 & 0 & 0.01 \\
\lam & \vanilla-\mini & 8 & 1e-4 & 5 & 0 & 0.01 \\
\midrule
\lam & \luni-\base & 8 & 1e-4 & 5 & 0 & 0.02 \\
\lam & \diverse-\base & 8 & 1e-4 & 5 & 0 & 0.01 \\
\lam & \para-\base & 8 & 8e-5 & 5 & 0.1 & 0.02 \\
\lam & \vanilla-\base & 8 & 8e-5 & 5 & 0.1 & 0.01 \\
\midrule
\rte & \luni-\mini & 16 & 1e-4 & 7 & 0.1 & 0.01 \\
\rte & \diverse-\mini & 16 & 8e-5 & 7 & 0.1 & 0.01 \\
\rte & \para-\mini & 16 & 8e-5 & 7 & 0.1 & 0.01 \\
\rte & \vanilla-\mini & 16 & 8e-5 & 5 & 0.1 & 0.01 \\
\midrule
\rte & \luni-\base & 16 & 5e-5 & 7 & 0.1 & 0.01 \\
\rte & \diverse-\base & 16 & 8e-5 & 5 & 0.1 & 0.01 \\
\rte & \para-\base & 16 & 1e-4 & 5 & 0.1 & 0.01 \\
\rte & \vanilla-\base & 16 & 1e-4 & 5 & 0.1 & 0.01 \\
\midrule
\sa & \luni-\mini & 8 & 8e-5 & 7 & 0 & 0.01 \\
\sa & \diverse-\mini & 16 & 1e-4 & 7 & 0 & 0.01 \\
\sa & \para-\mini & 8 & 8e-5 & 7 & 0 & 0.01 \\
\sa & \vanilla-\mini & 16 & 1e-4 & 7 & 0 & 0 \\
\midrule
\sa & \luni-\base & 16 & 1e-4 & 5 & 0 & 0.01 \\
\sa & \diverse-\base & 16 & 1e-4 & 5 & 0 & 0.01 \\
\sa & \para-\base & 8 & 8e-5 & 5 & 0 & 0.01 \\
\sa & \vanilla-\base & 16 & 1e-4 & 5 & 0 & 0.01 \\
\midrule
\id & \luni-\mini & 8 & 1e-4 & 7 & 0 & 0 \\
\id & \diverse-\mini & 8 & 1e-4 & 7 & 0.1 & 0.01 \\
\id & \para-\mini & 8 & 1e-4 & 7 & 0 & 0 \\
\id & \vanilla-\mini & 8 & 1e-4 & 7 & 0 & 0 \\
\midrule
\id & \luni-\base & 8 & 8e-5 & 5 & 0 & 0 \\
\id & \diverse-\base & 8 & 8e-5 & 5 & 0 & 0 \\
\id & \para-\base & 8 & 8e-5 & 5 & 0.1 & 0.01 \\
\id & \vanilla-\base & 8 & 8e-5 & 5 & 0 & 0 \\
\midrule
\tc & \luni-\mini & 16 & 1e-4 & 7 & 0.1 & 0.01 \\
\tc & \diverse-\mini & 8 & 1e-4 & 7 & 0.1 & 0.01 \\
\tc & \para-\mini & 8 & 1e-4 & 7 & 0 & 0.01 \\
\tc & \vanilla-\mini & 8 & 8e-5 & 5 & 0 & 0.01\\
\midrule
\tc & \luni-\base & 16 & 1e-4 & 5 & 0.1 & 0.01 \\
\tc & \diverse-\base & 16 & 8e-5 & 5 & 0 & 0.01 \\
\tc & \para-\base & 16 & 8e-5 & 5 & 0.1 & 0.01 \\
\tc & \vanilla-\base & 8 & 8e-5 & 5 & 0.1 & 0.01 \\
\bottomrule
\end{tabular}
\caption{Best sweep configurations for \textsc{ltzGLUE} tasks (except \ner, listed in \cref{tab:best-sweep-params-other}).}
\label{tab:best-sweep-params-ltzglue}
\end{table*}

\begin{table*}[ht]
\centering
\small
\begin{tabular}{llrrrrr}
\toprule
\textbf{Task} & \textbf{Model} & \multicolumn{1}{l}{\textbf{Batch Size}} & \multicolumn{1}{l}{\textbf{Learning Rate}} & \multicolumn{1}{l}{\textbf{Num Epochs}} & \multicolumn{1}{l}{\textbf{Warmup Ratio}} & \multicolumn{1}{l}{\textbf{Weight Decay}} \\
\midrule
\ic & \luni-\mini & 8 & 1e-4 & 7 & 0.1 & 0 \\
\ic & \diverse-\mini & 8 & 1e-4 & 7 & 0.1 & 0 \\
\ic & \para-\mini & 8 & 1e-4 & 7 & 0.1 & 0 \\
\ic & \vanilla-\mini & 8 & 1e-4 & 7 & 0 & 0.01 \\
\midrule
\ic & \luni-\base & 8 & 1e-4 & 5 & 0 & 0.01 \\
\ic & \diverse-\base & 8 & 1e-4 & 7 & 0.1 & 0.01 \\
\ic & \para-\base & 8 & 1e-4 & 7 & 0.1 & 0 \\
\ic & \vanilla-\base & 8 & 1e-4 & 7 & 0.1 & 0 \\
\midrule
\pos & \luni-\mini & 8 & 1e-4 & 5 & 0.1 & 0.01 \\
\pos & \diverse-\mini & 8 & 1e-4 & 5 & 0 & 0 \\
\pos & \para-\mini & 8 & 1e-4 & 7 & 0 & 0.01 \\
\pos & \vanilla-\mini & 8 & 1e-4 & 7 & 0.1 & 0 \\
\midrule
\pos & \luni-\base & 8 & 1e-4 & 7 & 0 & 0.01 \\
\pos & \diverse-\base & 8 & 1e-4 & 7 & 0.1 & 0.01 \\
\pos & \para-\base & 8 & 1e-4 & 5 & 0 & 0 \\
\pos & \vanilla-\base & 8 & 1e-4 & 7 & 0.1 & 0.01 \\
\midrule
\ner & \luni-\mini & 8 & 1e-4 & 7 & 0.1 & 0 \\
\ner & \diverse-\mini & 8 & 1e-4 & 7 & 0.1 & 0.01 \\
\ner & \para-\mini & 8 & 1e-4 & 5 & 0 & 0.01 \\
\ner & \vanilla-\mini & 8 & 1e-4 & 7 & 0 & 0.01 \\
\midrule
\ner & \luni-\base & 8 & 1e-4 & 5 & 0 & 0.01 \\
\ner & \diverse-\base & 8 & 1e-4 & 7 & 0 & 0 \\
\ner & \para-\base & 8 & 8e-5 & 7 & 0 & 0 \\
\ner & \vanilla-\base & 8 & 8e-5 & 7 & 0 & 0.01 \\
\bottomrule
\end{tabular}
\caption{Best sweep configurations for \ic, \pos, and \ner.}
\label{tab:best-sweep-params-other}
\end{table*}

\begin{table*}[ht]
\centering
\small
\begin{tabular}{llrrrrr}
\toprule
\textbf{Task} & \textbf{Model} & \multicolumn{1}{l}{\textbf{Batch Size}} & \multicolumn{1}{l}{\textbf{Learning Rate}} & \multicolumn{1}{l}{\textbf{Num Epochs}} & \multicolumn{1}{l}{\textbf{Warmup Ratio}} & \multicolumn{1}{l}{\textbf{Weight Decay}} \\
\midrule
\hc & \encname-\mini & 8 & 1e-4 & 7 & 0.1 & 0 \\
\hc & \encname-\base & 8 & 3e-5 & 7 & 0.1 & 0 \\
\midrule
\lab & \encname-\mini & 8 & 1e-4 & 5 & 0.1 & 0.01 \\
\lab & \encname-\base & 8 & 1e-4 & 7 & 0.1 & 0.01 \\
\midrule
\lam & \encname-\mini & 8 & 1e-4 & 5 & 0.1 & 0.02 \\
\lam & \encname-\base & 8 & 8e-5 & 7 & 0 & 0.02 \\
\midrule
\rte & \encname-\mini & 16 & 1e-4 & 7 & 0.1 & 0.01 \\
\rte & \encname-\base & 16 & 1e-4 & 7 & 0.1 & 0.01 \\
\midrule
\sa & \encname-\mini & 8 & 1e-4 & 7 & 0 & 0.01 \\
\sa & \encname-\base & 8 & 1e-4 & 5 & 0 & 0.01 \\
\midrule
\id & \encname-\mini & 8 & 1e-4 & 7 & 0 & 0.01 \\
\id & \encname-\base & 8 & 1e-4 & 5 & 0 & 0.01 \\
\midrule
\tc & \encname-\mini & 8 & 1e-4 & 5 & 0 & 0.01 \\
\tc & \encname-\base & 8 & 8e-5 & 7 & 0 & 0.01 \\
\midrule
\ic & \encname-\mini & 8 & 1e-4 & 7 & 0 & 0 \\
\ic & \encname-\base & 8 & 1e-4 & 7 & 0 & 0.01 \\
\midrule
\pos & \encname-\mini & 8 & 1e-4 & 7 & 0.1 & 0 \\
\pos & \encname-\base & 8 & 1e-4 & 7 & 0 & 0 \\
\midrule
\ner & \encname-\mini & 8 & 1e-4 & 7 & 0.1 & 0 \\
\ner & \encname-\base & 8 & 1e-4 & 7 & 0.1 & 0 \\
\bottomrule
\end{tabular}
\caption{Best sweep configurations for \encname models.}
\label{tab:best-sweep-params-glux}
\end{table*}

\begin{table*}[ht]
\centering
\small
\begin{tabular}{llrrrrr}
\toprule
\textbf{Task} & \textbf{Model} & \multicolumn{1}{l}{\textbf{Batch Size}} & \multicolumn{1}{l}{\textbf{Learning Rate}} & \multicolumn{1}{l}{\textbf{Num Epochs}} & \multicolumn{1}{l}{\textbf{Warmup Ratio}} & \multicolumn{1}{l}{\textbf{Weight Decay}} \\
\midrule
\ic & \textsc{LuxemBERT} & 8 & 1e-4 & 5 & 0 & 0 \\
\ic & \textsc{mmBERT} & 8 & 8e-5 & 7 & 0.1 & 0.01\\
\midrule
\pos & \textsc{LuxemBERT} & 8 & 8e-5 & 5 & 0.1 & 0 \\
\pos & \textsc{mmBERT} & 8 & 1e-4 & 5 & 0.1 & 0 \\
\bottomrule
\end{tabular}
\caption{Best sweep configurations for \textsc{LuxemBERT} and \textsc{mmBERT} for \ic and \pos, other configurations are drawn from \citet{plum-etal-2026-ltzglue}.}
\label{tab:best-sweep-params-luxmm}
\end{table*}

We select our sweep ranges based on the best hyperparameters for \encname-\mini and \encname-\base found by the \textsc{ltzGLUE} authors \cite{plum-etal-2026-ltzglue}, basing \pos on \ner, and \ic on \id. To keep sweeps feasible, for \rte we choose the conservative values for warmup ratio and weight decay, as the best hyperparameters differed for \encname-\mini and \encname-\base across all values. Hyperparameter ranges are shown in \cref{tab:sweep-ranges}; we use the same ranges for all models.

Since the \textsc{ltzGLUE} authors \cite{plum-etal-2026-ltzglue} found high variability across seeds, we conduct our sweeps by training three seeds for each configuration, and select the best configuration based on the mean \Fone across the three seeds. \Fone is computed on the development set. We use Weights \& Biases version 0.23.1.

Best configurations per task over our models are shown in \cref{tab:best-sweep-params-ltzglue} for \textsc{ltzGLUE} excluding \ner; best configurations for \ner, \ic, and \pos are shown in \cref{tab:best-sweep-params-other}. Best configurations per task are shown in \cref{tab:best-sweep-params-glux} for \encname models and in \cref{tab:best-sweep-params-luxmm} for \textsc{LuxemBERT} and \textsc{mmBERT}.

\paragraph{Computational Resources}
We use several 20GB MIG partitions of NVIDIA A100-SXM4-80GB GPUs to conduct the sweeps. Depending on model and task dataset size, multiple runs were conducted in parallel on each partition, for a total of $5{,}760$ runs ranging in duration from 30 minutes to roughly 5 hours, which includes evaluation on the test sets and destandardised test sets.

\section{ASO Testing Details}\label{app:aso-details}
\citet{dror-etal-2019-deep-fix} proposed using Almost Stochastic Order (ASO; \citealp{del2018optimal}) testing for comparing deep neural networks. Since such networks have many sources of variation such as hyperparameters or random seeds, simply comparing mean values does not suffice. Instead, ASO compares score distributions of models to give an estimate of how consistently one model outperforms another.

Suppose we are comparing model A with model B, with cumulative distribution functions (CDFs) of $F_A$ and $F_B$, respectively. Model A \textit{stochastically dominates} model B if $F_A(t) \leq F_B(t)$ for all $t$ \cite{Lehmann1955OrderedFO}. However, fulfilling this strict condition is rare in practice \cite{dror-etal-2019-deep-fix}. Thus, \textit{Almost} Stochastic Order instead quantifies how close model A comes to stochastically dominating B through a violation ratio $\varepsilon$.

Concretely, we fine-tune each model with $n = 3$ seeds for each task. Let $a_{(1)} \leq \dots \leq a_{(n)}$ and $b_{(1)} \leq \dots \leq b_{(n)}$ be the sorted scores of A and B on a particular task. If we pair them in order (best with best and worst with worst), the empirical violation ratio $\hat{\varepsilon}$ is the fraction of the total gap between A and B that comes from A underperforming B:

$$\hat{\varepsilon} = \frac{\sum_{i:\, a_{(i)} < b_{(i)}} (a_{(i)} - b_{(i)})^2}{\sum_{i=1}^{n} (a_{(i)} - b_{(i)})^2}.$$

$\hat{\varepsilon} = 0$ means A beats B in every pair, and $\hat{\varepsilon} < 0.5$ means A almost dominates B. $\hat{\varepsilon}$ is an empirical estimate of the true $\varepsilon$; to account for uncertainty from a small $n$, \citet{dror-etal-2019-deep-fix} define an upper confidence bound on $\varepsilon$:

$$\varepsilon_{\min} = \hat{\varepsilon} - \hat{\sigma}\,\Phi^{-1}(\alpha),$$

where $\hat{\sigma}$ is the standard deviation of $\hat{\varepsilon}$ estimated via bootstrapping, and $\Phi^{-1}$ the inverse standard normal CDF at significance level $\alpha$. A almost stochastically dominates B if $\varepsilon_{\min}$ is less than some threshold $\tau$; we follow \citet{ulmer2022deep} in using $\tau=0.2$ and $\alpha=0.05$ (Bonferroni-corrected). We refer interested readers to \citet{dror-etal-2019-deep-fix} for a detailed explanation of the method, as well as an analysis of its practical considerations.

\section{ASO Testing Full Results}
\begin{table*}
\centering
\begin{tabular}{ll|ccc|ccc|cc}
 &  & \multicolumn{3}{c|}{\mini} & \multicolumn{3}{c|}{\base} & \multicolumn{2}{c}{} \\
 &  & \diverse & \para & \vanilla & \diverse & \para & \vanilla & Wins & Losses \\
\midrule
\multirow{3}{*}{\mini} & \diverse &  & \cellcolor[HTML]{DDF1E8}2/10 & \cellcolor[HTML]{FFFFFF}0/10 & \cellcolor[HTML]{FFFFFF}0/10 & \cellcolor[HTML]{FFFFFF}0/10 & \cellcolor[HTML]{FFFFFF}0/10 & \cellcolor[HTML]{F8FCFA}2/50 & \cellcolor[HTML]{F2BEB9}25/50 \\
 & \para & \cellcolor[HTML]{EEF8F3}1/10 &  & \cellcolor[HTML]{FFFFFF}0/10 & \cellcolor[HTML]{FFFFFF}0/10 & \cellcolor[HTML]{FFFFFF}0/10 & \cellcolor[HTML]{FFFFFF}0/10 & \cellcolor[HTML]{FCFEFD}1/50 & \cellcolor[HTML]{F2BBB6}26/50 \\
 & \vanilla & \cellcolor[HTML]{CDEBDC}3/10 & \cellcolor[HTML]{CDEBDC}3/10 &  & \cellcolor[HTML]{FFFFFF}0/10 & \cellcolor[HTML]{FFFFFF}0/10 & \cellcolor[HTML]{FFFFFF}0/10 & \cellcolor[HTML]{EBF7F1}6/50 & \cellcolor[HTML]{F8D8D5}15/50 \\
\midrule
\multirow{3}{*}{\base} & \diverse & \cellcolor[HTML]{89CFAD}7/10 & \cellcolor[HTML]{89CFAD}7/10 & \cellcolor[HTML]{ABDDC4}5/10 &  & \cellcolor[HTML]{EEF8F3}1/10 & \cellcolor[HTML]{FFFFFF}0/10 & \cellcolor[HTML]{BCE4D0}20/50 & \cellcolor[HTML]{FCEDEB}7/50 \\
 & \para & \cellcolor[HTML]{89CFAD}7/10 & \cellcolor[HTML]{89CFAD}7/10 & \cellcolor[HTML]{ABDDC4}5/10 & \cellcolor[HTML]{CDEBDC}3/10 &  & \cellcolor[HTML]{FFFFFF}0/10 & \cellcolor[HTML]{B5E1CC}22/50 & \cellcolor[HTML]{FEFAF9}2/50 \\
 & \vanilla & \cellcolor[HTML]{89CFAD}7/10 & \cellcolor[HTML]{89CFAD}7/10 & \cellcolor[HTML]{ABDDC4}5/10 & \cellcolor[HTML]{BCE4D0}4/10 & \cellcolor[HTML]{EEF8F3}1/10 &  & \cellcolor[HTML]{AEDEC7}\textbf{24/50} & \cellcolor[HTML]{FFFFFF}\textbf{0/50} \\
\bottomrule
\end{tabular}
\caption{\textbf{By model pairs:} ASO test results for \textbf{standard tasks}, holding pretraining budget fixed (RQ1.2, \cref{sec:RQ1}). Each cell contains $m/n$, where $m$ is the count of times the row model beats the column model (ASO $\varepsilon_\text{min}$ < 0.2), and $n$ is the number of tasks. Wins/Losses count the wins/losses of the row models, bold indicates the highest/lowest count, respectively.}\label{tab:sig-rq1-std}
\end{table*}

\begin{table*}
\centering
\begin{tabular}{ll|cccccccccc}
\toprule
 &  & \textbf{\hc} & \textbf{\lab} & \textbf{\lam} & \textbf{\ner} & \textbf{\rte} & \textbf{\sa} & \textbf{\id} & \textbf{\tc} & \textbf{\ic} & \textbf{\pos} \\
\midrule
\multirow{3}{*}{\mini} & \diverse & \cellcolor[HTML]{FFFFFF}0/5 & \cellcolor[HTML]{DDF1E8}1/5 & \cellcolor[HTML]{FFFFFF}0/5 & \cellcolor[HTML]{DDF1E8}1/5 & \cellcolor[HTML]{FFFFFF}0/5 & \cellcolor[HTML]{FFFFFF}0/5 & \cellcolor[HTML]{FFFFFF}0/5 & \cellcolor[HTML]{FFFFFF}0/5 & \cellcolor[HTML]{FFFFFF}0/5 & \cellcolor[HTML]{FFFFFF}0/5 \\
 & \para & \cellcolor[HTML]{DDF1E8}1/5 & \cellcolor[HTML]{FFFFFF}0/5 & \cellcolor[HTML]{FFFFFF}0/5 & \cellcolor[HTML]{FFFFFF}0/5 & \cellcolor[HTML]{FFFFFF}0/5 & \cellcolor[HTML]{FFFFFF}0/5 & \cellcolor[HTML]{FFFFFF}0/5 & \cellcolor[HTML]{FFFFFF}0/5 & \cellcolor[HTML]{FFFFFF}0/5 & \cellcolor[HTML]{FFFFFF}0/5 \\
 & \vanilla & \cellcolor[HTML]{DDF1E8}1/5 & \cellcolor[HTML]{BCE4D0}2/5 & \cellcolor[HTML]{FFFFFF}0/5 & \cellcolor[HTML]{DDF1E8}1/5 & \cellcolor[HTML]{FFFFFF}0/5 & \cellcolor[HTML]{FFFFFF}0/5 & \cellcolor[HTML]{FFFFFF}0/5 & \cellcolor[HTML]{FFFFFF}0/5 & \cellcolor[HTML]{FFFFFF}0/5 & \cellcolor[HTML]{BCE4D0}2/5 \\
\midrule
\multirow{3}{*}{\base} & \diverse & \cellcolor[HTML]{9AD6B9}3/5 & \cellcolor[HTML]{9AD6B9}3/5 & \cellcolor[HTML]{FFFFFF}0/5 & \cellcolor[HTML]{9AD6B9}\textbf{3/5} & \cellcolor[HTML]{FFFFFF}0/5 & \cellcolor[HTML]{9AD6B9}\textbf{3/5} & \cellcolor[HTML]{79C9A1}\textbf{4/5} & \cellcolor[HTML]{BCE4D0}2/5 & \cellcolor[HTML]{FFFFFF}0/5 & \cellcolor[HTML]{BCE4D0}2/5 \\
 & \para & \cellcolor[HTML]{9AD6B9}3/5 & \cellcolor[HTML]{79C9A1}\textbf{4/5} & \cellcolor[HTML]{79C9A1}\textbf{4/5} & \cellcolor[HTML]{9AD6B9}\textbf{3/5} & \cellcolor[HTML]{FFFFFF}0/5 & \cellcolor[HTML]{BCE4D0}2/5 & \cellcolor[HTML]{FFFFFF}0/5 & \cellcolor[HTML]{9AD6B9}\textbf{3/5} & \cellcolor[HTML]{FFFFFF}0/5 & \cellcolor[HTML]{9AD6B9}\textbf{3/5} \\
 & \vanilla & \cellcolor[HTML]{57BB8A}\textbf{5/5} & \cellcolor[HTML]{79C9A1}\textbf{4/5} & \cellcolor[HTML]{79C9A1}\textbf{4/5} & \cellcolor[HTML]{9AD6B9}\textbf{3/5} & \cellcolor[HTML]{FFFFFF}0/5 & \cellcolor[HTML]{BCE4D0}2/5 & \cellcolor[HTML]{FFFFFF}0/5 & \cellcolor[HTML]{9AD6B9}\textbf{3/5} & \cellcolor[HTML]{FFFFFF}0/5 & \cellcolor[HTML]{9AD6B9}\textbf{3/5} \\
\bottomrule
\end{tabular}
\caption{\textbf{By task-model pairs:} ASO test results for \textbf{standard tasks}, holding pretraining budget fixed (RQ1.2, \cref{sec:RQ1}). Each cell contains $m/n$, where $m$ is the count of models the row model beats on the column task (ASO $\varepsilon_\text{min}$ < 0.2), and $n$ is the number of models it is compared against. Bold indicates the best model(s) per task.}\label{tab:sig-rq1-std-tasks}
\end{table*}

\begin{table*}
\centering
\begin{tabular}{ll|ccc|ccc|cc}
 &  & \multicolumn{3}{c|}{\mini} & \multicolumn{3}{c|}{\base} & \multicolumn{2}{c}{} \\
 &  & \diverse & \para & \vanilla & \diverse & \para & \vanilla & Wins & Losses \\
\midrule
\multirow{3}{*}{\mini} & \diverse &  & \cellcolor[HTML]{D5EEE2}2/8 & \cellcolor[HTML]{81CCA7}6/8 & \cellcolor[HTML]{FFFFFF}0/8 & \cellcolor[HTML]{FFFFFF}0/8 & \cellcolor[HTML]{EAF6F0}1/8 & \cellcolor[HTML]{D9F0E5}9/40 & \cellcolor[HTML]{F6D1CE}14/40 \\
 & \para & \cellcolor[HTML]{EAF6F0}1/8 &  & \cellcolor[HTML]{96D4B6}5/8 & \cellcolor[HTML]{FFFFFF}0/8 & \cellcolor[HTML]{FFFFFF}0/8 & \cellcolor[HTML]{EAF6F0}1/8 & \cellcolor[HTML]{E2F3EB}7/40 & \cellcolor[HTML]{F4C7C4}17/40 \\
 & \vanilla & \cellcolor[HTML]{FFFFFF}0/8 & \cellcolor[HTML]{EAF6F0}1/8 &  & \cellcolor[HTML]{FFFFFF}0/8 & \cellcolor[HTML]{FFFFFF}0/8 & \cellcolor[HTML]{FFFFFF}0/8 & \cellcolor[HTML]{FBFDFC}1/40 & \cellcolor[HTML]{EC9992}31/40 \\
\midrule
\multirow{3}{*}{\base} & \diverse & \cellcolor[HTML]{81CCA7}6/8 & \cellcolor[HTML]{81CCA7}6/8 & \cellcolor[HTML]{6CC499}7/8 &  & \cellcolor[HTML]{D5EEE2}2/8 & \cellcolor[HTML]{96D4B6}5/8 & \cellcolor[HTML]{92D3B3}\textbf{26/40} & \cellcolor[HTML]{FEF8F8}\textbf{2/40} \\
 & \para & \cellcolor[HTML]{96D4B6}5/8 & \cellcolor[HTML]{81CCA7}6/8 & \cellcolor[HTML]{6CC499}7/8 & \cellcolor[HTML]{D5EEE2}2/8 &  & \cellcolor[HTML]{ABDDC4}4/8 & \cellcolor[HTML]{9AD6B9}24/40 & \cellcolor[HTML]{FDF5F4}3/40 \\
 & \vanilla & \cellcolor[HTML]{D5EEE2}2/8 & \cellcolor[HTML]{D5EEE2}2/8 & \cellcolor[HTML]{81CCA7}6/8 & \cellcolor[HTML]{FFFFFF}0/8 & \cellcolor[HTML]{EAF6F0}1/8 &  & \cellcolor[HTML]{D1ECDF}11/40 & \cellcolor[HTML]{F8DBD8}11/40 \\
\bottomrule
\end{tabular}
\caption{\textbf{By model pairs:} ASO test results for \textbf{destandardised tasks}, holding pretraining budget fixed (RQ1.2,  \cref{sec:RQ1}). Each cell contains $m/n$, where $m$ is the count of times the row model beats the column model (ASO $\varepsilon_\text{min}$ < 0.2), and $n$ is the number of tasks. Wins/Losses count the wins/losses of the row models, bold indicates the highest/lowest count, respectively.}\label{tab:sig-rq1-dstd}
\end{table*}

\begin{table*}
\centering
\begin{tabular}{ll|cccccccc}
\toprule
 &  & \textbf{\hc} & \textbf{\ner} & \textbf{\rte} & \textbf{\sa} & \textbf{\id} & \textbf{\tc} & \textbf{\ic} & \textbf{\pos} \\
\midrule
\multirow{3}{*}{\mini} & \diverse & \cellcolor[HTML]{DDF1E8}1/5 & \cellcolor[HTML]{9AD6B9}3/5 & \cellcolor[HTML]{FFFFFF}0/5 & \cellcolor[HTML]{DDF1E8}1/5 & \cellcolor[HTML]{DDF1E8}1/5 & \cellcolor[HTML]{DDF1E8}1/5 & \cellcolor[HTML]{FFFFFF}0/5 & \cellcolor[HTML]{BCE4D0}2/5 \\
 & \para & \cellcolor[HTML]{BCE4D0}2/5 & \cellcolor[HTML]{DDF1E8}1/5 & \cellcolor[HTML]{FFFFFF}0/5 & \cellcolor[HTML]{DDF1E8}1/5 & \cellcolor[HTML]{DDF1E8}1/5 & \cellcolor[HTML]{BCE4D0}2/5 & \cellcolor[HTML]{FFFFFF}0/5 & \cellcolor[HTML]{FFFFFF}0/5 \\
 & \vanilla & \cellcolor[HTML]{FFFFFF}0/5 & \cellcolor[HTML]{FFFFFF}0/5 & \cellcolor[HTML]{FFFFFF}0/5 & \cellcolor[HTML]{FFFFFF}0/5 & \cellcolor[HTML]{FFFFFF}0/5 & \cellcolor[HTML]{FFFFFF}0/5 & \cellcolor[HTML]{FFFFFF}0/5 & \cellcolor[HTML]{DDF1E8}1/5 \\
\midrule
\multirow{3}{*}{\base} & \diverse & \cellcolor[HTML]{9AD6B9}\textbf{3/5} & \cellcolor[HTML]{79C9A1}\textbf{4/5} & \cellcolor[HTML]{FFFFFF}0/5 & \cellcolor[HTML]{79C9A1}4/5 & \cellcolor[HTML]{79C9A1}\textbf{4/5} & \cellcolor[HTML]{BCE4D0}2/5 & \cellcolor[HTML]{79C9A1}\textbf{4/5} & \cellcolor[HTML]{57BB8A}\textbf{5/5} \\
 & \para & \cellcolor[HTML]{9AD6B9}\textbf{3/5} & \cellcolor[HTML]{79C9A1}\textbf{4/5} & \cellcolor[HTML]{FFFFFF}0/5 & \cellcolor[HTML]{57BB8A}\textbf{5/5} & \cellcolor[HTML]{DDF1E8}1/5 & \cellcolor[HTML]{57BB8A}\textbf{5/5} & \cellcolor[HTML]{79C9A1}\textbf{4/5} & \cellcolor[HTML]{BCE4D0}2/5 \\
 & \vanilla & \cellcolor[HTML]{9AD6B9}\textbf{3/5} & \cellcolor[HTML]{DDF1E8}1/5 & \cellcolor[HTML]{FFFFFF}0/5 & \cellcolor[HTML]{DDF1E8}1/5 & \cellcolor[HTML]{DDF1E8}1/5 & \cellcolor[HTML]{DDF1E8}1/5 & \cellcolor[HTML]{FFFFFF}0/5 & \cellcolor[HTML]{79C9A1}4/5 \\
\bottomrule
\end{tabular}
\caption{\textbf{By task-model pairs:} ASO test results for \textbf{destandardised tasks}, holding pretraining budget fixed (RQ1.2,  \cref{sec:RQ1}). Each cell contains $m/n$, where $m$ is the count of models the row model beats on the column task (ASO $\varepsilon_\text{min}$ < 0.2), and $n$ is the number of models it is compared against. Bold indicates the best model(s) per task.}\label{tab:sig-rq1-dstd-tasks}
\end{table*}

We include here detailed ASO results (\cref{sec:aso}) for the different research questions. Full pairwise comparisons can be found at \href{https://github.com/mainlp/lux-data-diversity}{https://github.com/mainlp/lux-data-diversity}.

\subsection{RQ1.2: How does data diversity impact performance and robustness? (\cref{sec:RQ1})}\label{app:RQ1}
For this question, we compare models \diverse, \para, and \vanilla to keep the pretraining token budget fixed.

\noindent\textbf{standard}: \cref{tab:sig-rq1-std} contains the results for standard test data, showing pairwise model wins and losses, and \cref{tab:sig-rq1-std-tasks} shows the model wins per task.

\noindent\textbf{destandardised}: \cref{tab:sig-rq1-dstd} contains model wins and losses for destandardised test data; \cref{tab:sig-rq1-dstd-tasks} shows model wins per task.

\begin{table*}
\centering
\begin{tabular}{ll|cc|cc|cc}
 &  & \multicolumn{2}{c|}{\mini} & \multicolumn{2}{c|}{\base} & \multicolumn{2}{c}{} \\
 &  & \vanilla & \encname & \vanilla & \encname & Wins & Losses \\
\midrule
\multirow{2}{*}{\mini} & \vanilla &  & \cellcolor[HTML]{EEF8F3}1/10 & \cellcolor[HTML]{FFFFFF}0/10 & \cellcolor[HTML]{CDEBDC}3/10 & \cellcolor[HTML]{E9F6EF}4/30 & \cellcolor[HTML]{FAE5E3}6/30 \\
 & \encname & \cellcolor[HTML]{FFFFFF}0/10 &  & \cellcolor[HTML]{FFFFFF}0/10 & \cellcolor[HTML]{DDF1E8}2/10 & \cellcolor[HTML]{F4FAF7}2/30 & \cellcolor[HTML]{F8D8D5}9/30 \\
\midrule
\multirow{2}{*}{\base} & \vanilla & \cellcolor[HTML]{ABDDC4}5/10 & \cellcolor[HTML]{9AD6B9}6/10 &  & \cellcolor[HTML]{9AD6B9}6/10 & \cellcolor[HTML]{A0D8BD}\textbf{17/30} & \cellcolor[HTML]{FFFFFF}\textbf{0/30} \\
 & \encname & \cellcolor[HTML]{EEF8F3}1/10 & \cellcolor[HTML]{DDF1E8}2/10 & \cellcolor[HTML]{FFFFFF}0/10 &  & \cellcolor[HTML]{EEF8F3}3/30 & \cellcolor[HTML]{F6CFCC}11/30 \\
\bottomrule
\end{tabular}
\caption{\textbf{By model pairs:} ASO test results for \textbf{standard tasks}, holding pretraining data fixed and varying tokeniser training data (RQ2, \cref{sec:RQ2}). Each cell contains $m/n$, where $m$ is the count of times the row model beats the column model (ASO $\varepsilon_\text{min}$ < 0.2), and $n$ is the number of tasks. Wins/Losses count the wins/losses of the row models, bold indicates the highest/lowest count, respectively.}\label{tab:sig-rq2-std}
\end{table*}

\begin{table*}
\centering
\begin{tabular}{ll|cccccccccc}
\toprule
 &  & \textbf{\hc} & \textbf{\lab} & \textbf{\lam} & \textbf{\ner} & \textbf{\rte} & \textbf{\sa} & \textbf{\id} & \textbf{\tc} & \textbf{\ic} & \textbf{\pos} \\
\midrule
\multirow{2}{*}{\mini} & \vanilla & \cellcolor[HTML]{C7E8D8}1/3 & \cellcolor[HTML]{C7E8D8}1/3 & \cellcolor[HTML]{FFFFFF}0/3 & \cellcolor[HTML]{FFFFFF}0/3 & \cellcolor[HTML]{FFFFFF}0/3 & \cellcolor[HTML]{FFFFFF}0/3 & \cellcolor[HTML]{FFFFFF}0/3 & \cellcolor[HTML]{FFFFFF}0/3 & \cellcolor[HTML]{C7E8D8}\textbf{1/3} & \cellcolor[HTML]{C7E8D8}1/3 \\
 & \encname & \cellcolor[HTML]{C7E8D8}1/3 & \cellcolor[HTML]{FFFFFF}0/3 & \cellcolor[HTML]{FFFFFF}0/3 & \cellcolor[HTML]{FFFFFF}0/3 & \cellcolor[HTML]{FFFFFF}0/3 & \cellcolor[HTML]{FFFFFF}0/3 & \cellcolor[HTML]{FFFFFF}0/3 & \cellcolor[HTML]{FFFFFF}0/3 & \cellcolor[HTML]{C7E8D8}\textbf{1/3} & \cellcolor[HTML]{FFFFFF}0/3 \\
\midrule
\multirow{2}{*}{\base} & \vanilla & \cellcolor[HTML]{57BB8A}\textbf{3/3} & \cellcolor[HTML]{57BB8A}\textbf{3/3} & \cellcolor[HTML]{57BB8A}\textbf{3/3} & \cellcolor[HTML]{8FD2B1}\textbf{2/3} & \cellcolor[HTML]{FFFFFF}0/3 & \cellcolor[HTML]{FFFFFF}0/3 & \cellcolor[HTML]{FFFFFF}0/3 & \cellcolor[HTML]{57BB8A}\textbf{3/3} & \cellcolor[HTML]{C7E8D8}\textbf{1/3} & \cellcolor[HTML]{8FD2B1}\textbf{2/3} \\
 & \encname & \cellcolor[HTML]{FFFFFF}0/3 & \cellcolor[HTML]{FFFFFF}0/3 & \cellcolor[HTML]{FFFFFF}0/3 & \cellcolor[HTML]{8FD2B1}\textbf{2/3} & \cellcolor[HTML]{FFFFFF}0/3 & \cellcolor[HTML]{FFFFFF}0/3 & \cellcolor[HTML]{FFFFFF}0/3 & \cellcolor[HTML]{FFFFFF}0/3 & \cellcolor[HTML]{FFFFFF}0/3 & \cellcolor[HTML]{C7E8D8}1/3 \\
\bottomrule
\end{tabular}
\caption{\textbf{By task-model pairs:} ASO test results for \textbf{standard tasks}, holding pretraining data fixed and varying tokeniser training data (RQ2, \cref{sec:RQ2}). Each cell contains $m/n$, where $m$ is the count of models the row model beats on the column task (ASO $\varepsilon_\text{min}$ < 0.2), and $n$ is the number of models it is compared against. Bold indicates the best model(s) per task.}\label{tab:sig-rq2-std-tasks}
\end{table*}

\begin{table*}
\centering
\begin{tabular}{ll|cc|cc|cc}
 &  & \multicolumn{2}{c|}{\mini} & \multicolumn{2}{c|}{\base} & \multicolumn{2}{c}{} \\
 &  & \vanilla & \encname & \vanilla & \encname & Wins & Losses \\
\midrule
\multirow{2}{*}{\mini} & \vanilla &  & \cellcolor[HTML]{D5EEE2}2/8 & \cellcolor[HTML]{FFFFFF}0/8 & \cellcolor[HTML]{EAF6F0}1/8 & \cellcolor[HTML]{EAF6F0}3/24 & \cellcolor[HTML]{F4C3BF}11/24 \\
 & \encname & \cellcolor[HTML]{EAF6F0}1/8 &  & \cellcolor[HTML]{FFFFFF}0/8 & \cellcolor[HTML]{EAF6F0}1/8 & \cellcolor[HTML]{F1F9F5}2/24 & \cellcolor[HTML]{F2BEB9}12/24 \\
\midrule
\multirow{2}{*}{\base} & \vanilla & \cellcolor[HTML]{81CCA7}6/8 & \cellcolor[HTML]{6CC499}7/8 &  & \cellcolor[HTML]{ABDDC4}4/8 & \cellcolor[HTML]{88CFAC}\textbf{17/24} & \cellcolor[HTML]{FFFFFF}\textbf{0/24} \\
 & \encname & \cellcolor[HTML]{ABDDC4}4/8 & \cellcolor[HTML]{C0E6D3}3/8 & \cellcolor[HTML]{FFFFFF}0/8 &  & \cellcolor[HTML]{CEEBDD}7/24 & \cellcolor[HTML]{F9DEDC}6/24 \\
\bottomrule
\end{tabular}
\caption{\textbf{By model pairs:} ASO test results for \textbf{destandardised tasks}, holding pretraining data fixed and varying tokeniser training data (RQ2, \cref{sec:RQ2}). Each cell contains $m/n$, where $m$ is the count of times the row model beats the column model (ASO $\varepsilon_\text{min}$ < 0.2), and $n$ is the number of tasks. Wins/Losses count the wins/losses of the row models, bold indicates the highest/lowest count, respectively.}\label{tab:sig-rq2-dstd}
\end{table*}

\begin{table*}
\centering
\begin{tabular}{ll|cccccccc}
\toprule
 &  & \textbf{\hc} & \textbf{\ner} & \textbf{\rte} & \textbf{\sa} & \textbf{\id} & \textbf{\tc} & \textbf{\ic} & \textbf{\pos} \\
\midrule
\multirow{2}{*}{\mini} & \vanilla & \cellcolor[HTML]{FFFFFF}0/3 & \cellcolor[HTML]{FFFFFF}0/3 & \cellcolor[HTML]{FFFFFF}0/3 & \cellcolor[HTML]{FFFFFF}0/3 & \cellcolor[HTML]{C7E8D8}1/3 & \cellcolor[HTML]{FFFFFF}0/3 & \cellcolor[HTML]{8FD2B1}\textbf{2/3} & \cellcolor[HTML]{FFFFFF}0/3 \\
 & \encname & \cellcolor[HTML]{C7E8D8}1/3 & \cellcolor[HTML]{FFFFFF}0/3 & \cellcolor[HTML]{FFFFFF}0/3 & \cellcolor[HTML]{FFFFFF}0/3 & \cellcolor[HTML]{FFFFFF}0/3 & \cellcolor[HTML]{FFFFFF}0/3 & \cellcolor[HTML]{C7E8D8}1/3 & \cellcolor[HTML]{FFFFFF}0/3 \\
\midrule
\multirow{2}{*}{\base} & \vanilla & \cellcolor[HTML]{57BB8A}\textbf{3/3} & \cellcolor[HTML]{57BB8A}\textbf{3/3} & \cellcolor[HTML]{FFFFFF}0/3 & \cellcolor[HTML]{8FD2B1}\textbf{2/3} & \cellcolor[HTML]{8FD2B1}\textbf{2/3} & \cellcolor[HTML]{57BB8A}\textbf{3/3} & \cellcolor[HTML]{8FD2B1}\textbf{2/3} & \cellcolor[HTML]{8FD2B1}\textbf{2/3} \\
 & \encname & \cellcolor[HTML]{FFFFFF}0/3 & \cellcolor[HTML]{8FD2B1}2/3 & \cellcolor[HTML]{FFFFFF}0/3 & \cellcolor[HTML]{8FD2B1}\textbf{2/3} & \cellcolor[HTML]{FFFFFF}0/3 & \cellcolor[HTML]{C7E8D8}1/3 & \cellcolor[HTML]{FFFFFF}0/3 & \cellcolor[HTML]{8FD2B1}\textbf{2/3} \\
\bottomrule
\end{tabular}
\caption{\textbf{By task-model pairs:} ASO test results for \textbf{destandardised tasks}, holding pretraining data fixed and varying tokeniser training data (RQ2, \cref{sec:RQ2}). Each cell contains $m/n$, where $m$ is the count of models the row model beats on the column task (ASO $\varepsilon_\text{min}$ < 0.2), and $n$ is the number of models it is compared against. Bold indicates the best model(s) per task.}\label{tab:sig-rq2-dstd-tasks}
\end{table*}

\subsection{RQ2: How does the tokeniser training data affect downstream performance and robustness? (\cref{sec:RQ2})}\label{app:RQ2}
For this question, we compare models \vanilla and \encname to keep the pretraining data fixed, isolating the effect of tokeniser training data.

\noindent\textbf{standard}: \cref{tab:sig-rq2-std} shows pairwise model wins and losses; \cref{tab:sig-rq2-std-tasks} shows the model wins per task. 

\noindent\textbf{destandardised}: \cref{tab:sig-rq2-dstd} contains the results for destandardised test data; \cref{tab:sig-rq2-dstd-tasks} shows model wins per task.

\begin{table*}
\small
\centering
\resizebox{\textwidth}{!}{
\begin{tabular}{ll|ccccc|ccccc|cc|cc}
 &  & \multicolumn{5}{c|}{\mini} & \multicolumn{5}{c|}{\base} & \multicolumn{2}{c|}{} & \multicolumn{2}{c}{} \\
 &  & \rotatebox{90}{\luni} & \rotatebox{90}{\diverse} & \rotatebox{90}{\para} & \rotatebox{90}{\vanilla} & \rotatebox{90}{\encname} & \rotatebox{90}{\luni} & \rotatebox{90}{\diverse} & \rotatebox{90}{\para} & \rotatebox{90}{\vanilla} & \rotatebox{90}{\encname} & \rotatebox{90}{\textsc{LuxemBERT}} & \rotatebox{90}{\textsc{mmBERT}} & Wins & Losses \\
\midrule
\multirow{5}{*}{\mini} & \luni &  & \cellcolor[HTML]{EEF8F3}1/10 & \cellcolor[HTML]{EEF8F3}1/10 & \cellcolor[HTML]{FFFFFF}0/10 & \cellcolor[HTML]{EEF8F3}1/10 & \cellcolor[HTML]{FFFFFF}0/10 & \cellcolor[HTML]{FFFFFF}0/10 & \cellcolor[HTML]{FFFFFF}0/10 & \cellcolor[HTML]{FFFFFF}0/10 & \cellcolor[HTML]{DDF1E8}2/10 & \cellcolor[HTML]{CDEBDC}3/10 & \cellcolor[HTML]{DDF1E8}2/10 & \cellcolor[HTML]{F0F9F4}10/110 & \cellcolor[HTML]{F5C8C4}46/110 \\
 & \diverse & \cellcolor[HTML]{FFFFFF}0/10 &  & \cellcolor[HTML]{DDF1E8}2/10 & \cellcolor[HTML]{FFFFFF}0/10 & \cellcolor[HTML]{FFFFFF}0/10 & \cellcolor[HTML]{FFFFFF}0/10 & \cellcolor[HTML]{FFFFFF}0/10 & \cellcolor[HTML]{FFFFFF}0/10 & \cellcolor[HTML]{FFFFFF}0/10 & \cellcolor[HTML]{DDF1E8}2/10 & \cellcolor[HTML]{CDEBDC}3/10 & \cellcolor[HTML]{DDF1E8}2/10 & \cellcolor[HTML]{F1F9F5}9/110 & \cellcolor[HTML]{F3C1BD}52/110 \\
 & \para & \cellcolor[HTML]{FFFFFF}0/10 & \cellcolor[HTML]{EEF8F3}1/10 &  & \cellcolor[HTML]{FFFFFF}0/10 & \cellcolor[HTML]{FFFFFF}0/10 & \cellcolor[HTML]{FFFFFF}0/10 & \cellcolor[HTML]{FFFFFF}0/10 & \cellcolor[HTML]{FFFFFF}0/10 & \cellcolor[HTML]{FFFFFF}0/10 & \cellcolor[HTML]{DDF1E8}2/10 & \cellcolor[HTML]{CDEBDC}3/10 & \cellcolor[HTML]{CDEBDC}3/10 & \cellcolor[HTML]{F1F9F5}9/110 & \cellcolor[HTML]{F3C1BD}52/110 \\
 & \vanilla & \cellcolor[HTML]{DDF1E8}2/10 & \cellcolor[HTML]{CDEBDC}3/10 & \cellcolor[HTML]{CDEBDC}3/10 &  & \cellcolor[HTML]{EEF8F3}1/10 & \cellcolor[HTML]{FFFFFF}0/10 & \cellcolor[HTML]{FFFFFF}0/10 & \cellcolor[HTML]{FFFFFF}0/10 & \cellcolor[HTML]{FFFFFF}0/10 & \cellcolor[HTML]{CDEBDC}3/10 & \cellcolor[HTML]{CDEBDC}3/10 & \cellcolor[HTML]{DDF1E8}2/10 & \cellcolor[HTML]{E5F4ED}17/110 & \cellcolor[HTML]{F8DAD8}31/110 \\
 & \encname & \cellcolor[HTML]{EEF8F3}1/10 & \cellcolor[HTML]{DDF1E8}2/10 & \cellcolor[HTML]{DDF1E8}2/10 & \cellcolor[HTML]{FFFFFF}0/10 &  & \cellcolor[HTML]{FFFFFF}0/10 & \cellcolor[HTML]{FFFFFF}0/10 & \cellcolor[HTML]{FFFFFF}0/10 & \cellcolor[HTML]{FFFFFF}0/10 & \cellcolor[HTML]{DDF1E8}2/10 & \cellcolor[HTML]{CDEBDC}3/10 & \cellcolor[HTML]{CDEBDC}3/10 & \cellcolor[HTML]{EBF7F1}13/110 & \cellcolor[HTML]{F6CFCC}40/110 \\
\midrule
\multirow{5}{*}{\base} & \luni & \cellcolor[HTML]{79C9A1}8/10 & \cellcolor[HTML]{89CFAD}7/10 & \cellcolor[HTML]{9AD6B9}6/10 & \cellcolor[HTML]{ABDDC4}5/10 & \cellcolor[HTML]{9AD6B9}6/10 &  & \cellcolor[HTML]{BCE4D0}4/10 & \cellcolor[HTML]{CDEBDC}3/10 & \cellcolor[HTML]{EEF8F3}1/10 & \cellcolor[HTML]{89CFAD}7/10 & \cellcolor[HTML]{BCE4D0}4/10 & \cellcolor[HTML]{CDEBDC}3/10 & \cellcolor[HTML]{ADDEC6}54/110 & \cellcolor[HTML]{FEF9F9}\textbf{5/110} \\
 & \diverse & \cellcolor[HTML]{89CFAD}7/10 & \cellcolor[HTML]{89CFAD}7/10 & \cellcolor[HTML]{89CFAD}7/10 & \cellcolor[HTML]{ABDDC4}5/10 & \cellcolor[HTML]{89CFAD}7/10 & \cellcolor[HTML]{FFFFFF}0/10 &  & \cellcolor[HTML]{EEF8F3}1/10 & \cellcolor[HTML]{FFFFFF}0/10 & \cellcolor[HTML]{ABDDC4}5/10 & \cellcolor[HTML]{CDEBDC}3/10 & \cellcolor[HTML]{BCE4D0}4/10 & \cellcolor[HTML]{B9E3CE}46/110 & \cellcolor[HTML]{FBE8E7}19/110 \\
 & \para & \cellcolor[HTML]{89CFAD}7/10 & \cellcolor[HTML]{89CFAD}7/10 & \cellcolor[HTML]{89CFAD}7/10 & \cellcolor[HTML]{ABDDC4}5/10 & \cellcolor[HTML]{9AD6B9}6/10 & \cellcolor[HTML]{EEF8F3}1/10 & \cellcolor[HTML]{CDEBDC}3/10 &  & \cellcolor[HTML]{FFFFFF}0/10 & \cellcolor[HTML]{9AD6B9}6/10 & \cellcolor[HTML]{CDEBDC}3/10 & \cellcolor[HTML]{CDEBDC}3/10 & \cellcolor[HTML]{B6E1CC}48/110 & \cellcolor[HTML]{FCF0EE}13/110 \\
 & \vanilla & \cellcolor[HTML]{9AD6B9}6/10 & \cellcolor[HTML]{89CFAD}7/10 & \cellcolor[HTML]{89CFAD}7/10 & \cellcolor[HTML]{ABDDC4}5/10 & \cellcolor[HTML]{9AD6B9}6/10 & \cellcolor[HTML]{FFFFFF}0/10 & \cellcolor[HTML]{BCE4D0}4/10 & \cellcolor[HTML]{EEF8F3}1/10 &  & \cellcolor[HTML]{9AD6B9}6/10 & \cellcolor[HTML]{BCE4D0}4/10 & \cellcolor[HTML]{CDEBDC}3/10 & \cellcolor[HTML]{B4E1CB}49/110 & \cellcolor[HTML]{FDF5F5}8/110 \\
 & \encname & \cellcolor[HTML]{CDEBDC}3/10 & \cellcolor[HTML]{BCE4D0}4/10 & \cellcolor[HTML]{BCE4D0}4/10 & \cellcolor[HTML]{EEF8F3}1/10 & \cellcolor[HTML]{DDF1E8}2/10 & \cellcolor[HTML]{FFFFFF}0/10 & \cellcolor[HTML]{FFFFFF}0/10 & \cellcolor[HTML]{FFFFFF}0/10 & \cellcolor[HTML]{FFFFFF}0/10 &  & \cellcolor[HTML]{CDEBDC}3/10 & \cellcolor[HTML]{CDEBDC}3/10 & \cellcolor[HTML]{E0F3EA}20/110 & \cellcolor[HTML]{F5CBC7}44/110 \\
\midrule
 & \textsc{LuxemBERT} & \cellcolor[HTML]{9AD6B9}6/10 & \cellcolor[HTML]{89CFAD}7/10 & \cellcolor[HTML]{89CFAD}7/10 & \cellcolor[HTML]{BCE4D0}4/10 & \cellcolor[HTML]{ABDDC4}5/10 & \cellcolor[HTML]{EEF8F3}1/10 & \cellcolor[HTML]{CDEBDC}3/10 & \cellcolor[HTML]{CDEBDC}3/10 & \cellcolor[HTML]{CDEBDC}3/10 & \cellcolor[HTML]{BCE4D0}4/10 &  & \cellcolor[HTML]{CDEBDC}3/10 & \cellcolor[HTML]{B9E3CE}46/110 & \cellcolor[HTML]{F6D2CF}38/110 \\
 & \textsc{mmBERT} & \cellcolor[HTML]{9AD6B9}6/10 & \cellcolor[HTML]{9AD6B9}6/10 & \cellcolor[HTML]{9AD6B9}6/10 & \cellcolor[HTML]{9AD6B9}6/10 & \cellcolor[HTML]{9AD6B9}6/10 & \cellcolor[HTML]{CDEBDC}3/10 & \cellcolor[HTML]{ABDDC4}5/10 & \cellcolor[HTML]{ABDDC4}5/10 & \cellcolor[HTML]{BCE4D0}4/10 & \cellcolor[HTML]{ABDDC4}5/10 & \cellcolor[HTML]{9AD6B9}6/10 &  & \cellcolor[HTML]{A6DBC1}\textbf{58/110} & \cellcolor[HTML]{F8DAD8}31/110 \\
\bottomrule
\end{tabular}}
\caption{\textbf{By model pairs:} ASO test results for \textbf{standard tasks} over all models (RQ3, \cref{sec:RQ3}). Each cell contains $m/n$, where $m$ is the count of times the row model beats the column model (ASO $\varepsilon_\text{min}$ < 0.2), and $n$ is the number of tasks. Wins/Losses count the wins/losses of the row models, bold indicates the highest/lowest count, respectively.}\label{tab:sig-rq3-std}
\end{table*}

\begin{table*}
\small
\centering
\resizebox{\textwidth}{!}{
\begin{tabular}{ll|cccccccccc}
\toprule
 &  & \textbf{\hc} & \textbf{\lab} & \textbf{\lam} & \textbf{\ner} & \textbf{\rte} & \textbf{\sa} & \textbf{\id} & \textbf{\tc} & \textbf{\ic} & \textbf{\pos} \\
\midrule
\multirow{5}{*}{\mini} & \luni & \cellcolor[HTML]{D1ECDF}3/11 & \cellcolor[HTML]{E0F3EA}2/11 & \cellcolor[HTML]{C2E6D4}4/11 & \cellcolor[HTML]{FFFFFF}0/11 & \cellcolor[HTML]{FFFFFF}0/11 & \cellcolor[HTML]{FFFFFF}0/11 & \cellcolor[HTML]{FFFFFF}0/11 & \cellcolor[HTML]{FFFFFF}0/11 & \cellcolor[HTML]{F0F9F4}1/11 & \cellcolor[HTML]{FFFFFF}0/11 \\
 & \diverse & \cellcolor[HTML]{E0F3EA}2/11 & \cellcolor[HTML]{C2E6D4}4/11 & \cellcolor[HTML]{E0F3EA}2/11 & \cellcolor[HTML]{F0F9F4}1/11 & \cellcolor[HTML]{FFFFFF}0/11 & \cellcolor[HTML]{FFFFFF}0/11 & \cellcolor[HTML]{FFFFFF}0/11 & \cellcolor[HTML]{FFFFFF}0/11 & \cellcolor[HTML]{FFFFFF}0/11 & \cellcolor[HTML]{FFFFFF}0/11 \\
 & \para & \cellcolor[HTML]{D1ECDF}3/11 & \cellcolor[HTML]{E0F3EA}2/11 & \cellcolor[HTML]{E0F3EA}2/11 & \cellcolor[HTML]{FFFFFF}0/11 & \cellcolor[HTML]{FFFFFF}0/11 & \cellcolor[HTML]{F0F9F4}1/11 & \cellcolor[HTML]{FFFFFF}0/11 & \cellcolor[HTML]{FFFFFF}0/11 & \cellcolor[HTML]{F0F9F4}1/11 & \cellcolor[HTML]{FFFFFF}0/11 \\
 & \vanilla & \cellcolor[HTML]{D1ECDF}3/11 & \cellcolor[HTML]{A3DABF}6/11 & \cellcolor[HTML]{E0F3EA}2/11 & \cellcolor[HTML]{F0F9F4}1/11 & \cellcolor[HTML]{FFFFFF}0/11 & \cellcolor[HTML]{FFFFFF}0/11 & \cellcolor[HTML]{FFFFFF}0/11 & \cellcolor[HTML]{FFFFFF}0/11 & \cellcolor[HTML]{F0F9F4}1/11 & \cellcolor[HTML]{C2E6D4}4/11 \\
 & \encname & \cellcolor[HTML]{D1ECDF}3/11 & \cellcolor[HTML]{E0F3EA}2/11 & \cellcolor[HTML]{E0F3EA}2/11 & \cellcolor[HTML]{F0F9F4}1/11 & \cellcolor[HTML]{FFFFFF}0/11 & \cellcolor[HTML]{E0F3EA}2/11 & \cellcolor[HTML]{E0F3EA}2/11 & \cellcolor[HTML]{FFFFFF}0/11 & \cellcolor[HTML]{F0F9F4}1/11 & \cellcolor[HTML]{FFFFFF}0/11 \\
\midrule
\multirow{5}{*}{\base} & \luni & \cellcolor[HTML]{76C79F}9/11 & \cellcolor[HTML]{76C79F}\textbf{9/11} & \cellcolor[HTML]{76C79F}\textbf{9/11} & \cellcolor[HTML]{76C79F}9/11 & \cellcolor[HTML]{FFFFFF}0/11 & \cellcolor[HTML]{76C79F}\textbf{9/11} & \cellcolor[HTML]{E0F3EA}2/11 & \cellcolor[HTML]{FFFFFF}0/11 & \cellcolor[HTML]{E0F3EA}2/11 & \cellcolor[HTML]{B3E0CA}5/11 \\
 & \diverse & \cellcolor[HTML]{94D4B5}7/11 & \cellcolor[HTML]{85CEAA}8/11 & \cellcolor[HTML]{D1ECDF}3/11 & \cellcolor[HTML]{B3E0CA}5/11 & \cellcolor[HTML]{FFFFFF}0/11 & \cellcolor[HTML]{94D4B5}7/11 & \cellcolor[HTML]{85CEAA}\textbf{8/11} & \cellcolor[HTML]{D1ECDF}3/11 & \cellcolor[HTML]{F0F9F4}1/11 & \cellcolor[HTML]{C2E6D4}4/11 \\
 & \para & \cellcolor[HTML]{94D4B5}7/11 & \cellcolor[HTML]{76C79F}\textbf{9/11} & \cellcolor[HTML]{76C79F}\textbf{9/11} & \cellcolor[HTML]{B3E0CA}5/11 & \cellcolor[HTML]{FFFFFF}0/11 & \cellcolor[HTML]{C2E6D4}4/11 & \cellcolor[HTML]{F0F9F4}1/11 & \cellcolor[HTML]{B3E0CA}5/11 & \cellcolor[HTML]{F0F9F4}1/11 & \cellcolor[HTML]{94D4B5}7/11 \\
 & \vanilla & \cellcolor[HTML]{76C79F}9/11 & \cellcolor[HTML]{76C79F}\textbf{9/11} & \cellcolor[HTML]{76C79F}\textbf{9/11} & \cellcolor[HTML]{B3E0CA}5/11 & \cellcolor[HTML]{FFFFFF}0/11 & \cellcolor[HTML]{D1ECDF}3/11 & \cellcolor[HTML]{FFFFFF}0/11 & \cellcolor[HTML]{94D4B5}\textbf{7/11} & \cellcolor[HTML]{F0F9F4}1/11 & \cellcolor[HTML]{A3DABF}6/11 \\
 & \encname & \cellcolor[HTML]{F0F9F4}1/11 & \cellcolor[HTML]{E0F3EA}2/11 & \cellcolor[HTML]{E0F3EA}2/11 & \cellcolor[HTML]{B3E0CA}5/11 & \cellcolor[HTML]{FFFFFF}0/11 & \cellcolor[HTML]{D1ECDF}3/11 & \cellcolor[HTML]{FFFFFF}0/11 & \cellcolor[HTML]{D1ECDF}3/11 & \cellcolor[HTML]{FFFFFF}0/11 & \cellcolor[HTML]{C2E6D4}4/11 \\
\midrule
 & \textsc{LuxemBERT} & \cellcolor[HTML]{FFFFFF}0/11 & \cellcolor[HTML]{FFFFFF}0/11 & \cellcolor[HTML]{FFFFFF}0/11 & \cellcolor[HTML]{76C79F}9/11 & \cellcolor[HTML]{85CEAA}8/11 & \cellcolor[HTML]{D1ECDF}3/11 & \cellcolor[HTML]{85CEAA}\textbf{8/11} & \cellcolor[HTML]{D1ECDF}3/11 & \cellcolor[HTML]{57BB8A}\textbf{11/11} & \cellcolor[HTML]{C2E6D4}4/11 \\
 & \textsc{mmBERT} & \cellcolor[HTML]{57BB8A}\textbf{11/11} & \cellcolor[HTML]{F0F9F4}1/11 & \cellcolor[HTML]{F0F9F4}1/11 & \cellcolor[HTML]{66C195}\textbf{10/11} & \cellcolor[HTML]{57BB8A}\textbf{11/11} & \cellcolor[HTML]{FFFFFF}0/11 & \cellcolor[HTML]{FFFFFF}0/11 & \cellcolor[HTML]{B3E0CA}5/11 & \cellcolor[HTML]{85CEAA}8/11 & \cellcolor[HTML]{57BB8A}\textbf{11/11} \\
\bottomrule
\end{tabular}}
\caption{\textbf{By task-model pairs:} ASO test results for \textbf{standard tasks} over all models (RQ3, \cref{sec:RQ3}). Each cell contains $m/n$, where $m$ is the count of models the row model beats on the column task (ASO $\varepsilon_\text{min}$ < 0.2), and $n$ is the number of models it is compared against. Bold indicates the best model(s) per task.}\label{tab:sig-rq3-std-tasks}
\end{table*}

\begin{table*}
\small
\centering
\begin{tabular}{ll|ccccc|ccccc|cc|cc}
 &  & \multicolumn{5}{c|}{\mini} & \multicolumn{5}{c|}{\base} & \multicolumn{2}{c|}{} & \multicolumn{2}{c}{} \\
 &  & \rotatebox{90}{\luni} & \rotatebox{90}{\diverse} & \rotatebox{90}{\para} & \rotatebox{90}{\vanilla} & \rotatebox{90}{\encname} & \rotatebox{90}{\luni} & \rotatebox{90}{\diverse} & \rotatebox{90}{\para} & \rotatebox{90}{\vanilla} & \rotatebox{90}{\encname} & \rotatebox{90}{\textsc{LuxemBERT}} & \rotatebox{90}{\textsc{mmBERT}} & Wins & Losses \\
\midrule
\multirow{5}{*}{\mini} & \luni &  & \cellcolor[HTML]{EAF6F0}1/8 & \cellcolor[HTML]{EAF6F0}1/8 & \cellcolor[HTML]{96D4B6}5/8 & \cellcolor[HTML]{6CC499}7/8 & \cellcolor[HTML]{FFFFFF}0/8 & \cellcolor[HTML]{FFFFFF}0/8 & \cellcolor[HTML]{FFFFFF}0/8 & \cellcolor[HTML]{EAF6F0}1/8 & \cellcolor[HTML]{ABDDC4}4/8 & \cellcolor[HTML]{D5EEE2}2/8 & \cellcolor[HTML]{FFFFFF}0/8 & \cellcolor[HTML]{D7EFE3}21/88 & \cellcolor[HTML]{F8DAD7}25/88 \\
 & \diverse & \cellcolor[HTML]{FFFFFF}0/8 &  & \cellcolor[HTML]{D5EEE2}2/8 & \cellcolor[HTML]{81CCA7}6/8 & \cellcolor[HTML]{96D4B6}5/8 & \cellcolor[HTML]{FFFFFF}0/8 & \cellcolor[HTML]{FFFFFF}0/8 & \cellcolor[HTML]{FFFFFF}0/8 & \cellcolor[HTML]{EAF6F0}1/8 & \cellcolor[HTML]{ABDDC4}4/8 & \cellcolor[HTML]{C0E6D3}3/8 & \cellcolor[HTML]{FFFFFF}0/8 & \cellcolor[HTML]{D7EFE3}21/88 & \cellcolor[HTML]{F8DAD7}25/88 \\
 & \para & \cellcolor[HTML]{FFFFFF}0/8 & \cellcolor[HTML]{EAF6F0}1/8 &  & \cellcolor[HTML]{96D4B6}5/8 & \cellcolor[HTML]{81CCA7}6/8 & \cellcolor[HTML]{FFFFFF}0/8 & \cellcolor[HTML]{FFFFFF}0/8 & \cellcolor[HTML]{FFFFFF}0/8 & \cellcolor[HTML]{EAF6F0}1/8 & \cellcolor[HTML]{ABDDC4}4/8 & \cellcolor[HTML]{D5EEE2}2/8 & \cellcolor[HTML]{EAF6F0}1/8 & \cellcolor[HTML]{D9F0E4}20/88 & \cellcolor[HTML]{F6D2CF}30/88 \\
 & \vanilla & \cellcolor[HTML]{FFFFFF}0/8 & \cellcolor[HTML]{FFFFFF}0/8 & \cellcolor[HTML]{EAF6F0}1/8 &  & \cellcolor[HTML]{D5EEE2}2/8 & \cellcolor[HTML]{FFFFFF}0/8 & \cellcolor[HTML]{FFFFFF}0/8 & \cellcolor[HTML]{FFFFFF}0/8 & \cellcolor[HTML]{FFFFFF}0/8 & \cellcolor[HTML]{EAF6F0}1/8 & \cellcolor[HTML]{FFFFFF}0/8 & \cellcolor[HTML]{FFFFFF}0/8 & \cellcolor[HTML]{F7FCFA}4/88 & \cellcolor[HTML]{EDA39C}62/88 \\
 & \encname & \cellcolor[HTML]{FFFFFF}0/8 & \cellcolor[HTML]{FFFFFF}0/8 & \cellcolor[HTML]{EAF6F0}1/8 & \cellcolor[HTML]{EAF6F0}1/8 &  & \cellcolor[HTML]{FFFFFF}0/8 & \cellcolor[HTML]{FFFFFF}0/8 & \cellcolor[HTML]{FFFFFF}0/8 & \cellcolor[HTML]{FFFFFF}0/8 & \cellcolor[HTML]{EAF6F0}1/8 & \cellcolor[HTML]{FFFFFF}0/8 & \cellcolor[HTML]{FFFFFF}0/8 & \cellcolor[HTML]{F9FDFB}3/88 & \cellcolor[HTML]{EDA099}64/88 \\
\midrule
\multirow{5}{*}{\base} & \luni & \cellcolor[HTML]{96D4B6}5/8 & \cellcolor[HTML]{96D4B6}5/8 & \cellcolor[HTML]{96D4B6}5/8 & \cellcolor[HTML]{6CC499}7/8 & \cellcolor[HTML]{6CC499}7/8 &  & \cellcolor[HTML]{ABDDC4}4/8 & \cellcolor[HTML]{C0E6D3}3/8 & \cellcolor[HTML]{96D4B6}5/8 & \cellcolor[HTML]{96D4B6}5/8 & \cellcolor[HTML]{C0E6D3}3/8 & \cellcolor[HTML]{81CCA7}6/8 & \cellcolor[HTML]{96D4B6}\textbf{55/88} & \cellcolor[HTML]{FEF9F9}\textbf{4/88} \\
 & \diverse & \cellcolor[HTML]{ABDDC4}4/8 & \cellcolor[HTML]{81CCA7}6/8 & \cellcolor[HTML]{81CCA7}6/8 & \cellcolor[HTML]{6CC499}7/8 & \cellcolor[HTML]{6CC499}7/8 & \cellcolor[HTML]{FFFFFF}0/8 &  & \cellcolor[HTML]{D5EEE2}2/8 & \cellcolor[HTML]{96D4B6}5/8 & \cellcolor[HTML]{81CCA7}6/8 & \cellcolor[HTML]{96D4B6}5/8 & \cellcolor[HTML]{ABDDC4}4/8 & \cellcolor[HTML]{9CD7BA}52/88 & \cellcolor[HTML]{FCEDEC}12/88 \\
 & \para & \cellcolor[HTML]{81CCA7}6/8 & \cellcolor[HTML]{96D4B6}5/8 & \cellcolor[HTML]{81CCA7}6/8 & \cellcolor[HTML]{6CC499}7/8 & \cellcolor[HTML]{6CC499}7/8 & \cellcolor[HTML]{FFFFFF}0/8 & \cellcolor[HTML]{D5EEE2}2/8 &  & \cellcolor[HTML]{ABDDC4}4/8 & \cellcolor[HTML]{96D4B6}5/8 & \cellcolor[HTML]{ABDDC4}4/8 & \cellcolor[HTML]{96D4B6}5/8 & \cellcolor[HTML]{9ED8BB}51/88 & \cellcolor[HTML]{FCEDEC}12/88 \\
 & \vanilla & \cellcolor[HTML]{D5EEE2}2/8 & \cellcolor[HTML]{D5EEE2}2/8 & \cellcolor[HTML]{D5EEE2}2/8 & \cellcolor[HTML]{81CCA7}6/8 & \cellcolor[HTML]{6CC499}7/8 & \cellcolor[HTML]{FFFFFF}0/8 & \cellcolor[HTML]{FFFFFF}0/8 & \cellcolor[HTML]{EAF6F0}1/8 &  & \cellcolor[HTML]{ABDDC4}4/8 & \cellcolor[HTML]{D5EEE2}2/8 & \cellcolor[HTML]{EAF6F0}1/8 & \cellcolor[HTML]{CBEADB}27/88 & \cellcolor[HTML]{F8DDDA}23/88 \\
 & \encname & \cellcolor[HTML]{EAF6F0}1/8 & \cellcolor[HTML]{EAF6F0}1/8 & \cellcolor[HTML]{EAF6F0}1/8 & \cellcolor[HTML]{ABDDC4}4/8 & \cellcolor[HTML]{C0E6D3}3/8 & \cellcolor[HTML]{FFFFFF}0/8 & \cellcolor[HTML]{EAF6F0}1/8 & \cellcolor[HTML]{D5EEE2}2/8 & \cellcolor[HTML]{FFFFFF}0/8 &  & \cellcolor[HTML]{FFFFFF}0/8 & \cellcolor[HTML]{EAF6F0}1/8 & \cellcolor[HTML]{E4F4EC}14/88 & \cellcolor[HTML]{F3BFBB}43/88 \\
\midrule
 & \textsc{LuxemBERT} & \cellcolor[HTML]{C0E6D3}3/8 & \cellcolor[HTML]{D5EEE2}2/8 & \cellcolor[HTML]{D5EEE2}2/8 & \cellcolor[HTML]{6CC499}7/8 & \cellcolor[HTML]{81CCA7}6/8 & \cellcolor[HTML]{D5EEE2}2/8 & \cellcolor[HTML]{C0E6D3}3/8 & \cellcolor[HTML]{D5EEE2}2/8 & \cellcolor[HTML]{D5EEE2}2/8 & \cellcolor[HTML]{ABDDC4}4/8 &  & \cellcolor[HTML]{ABDDC4}4/8 & \cellcolor[HTML]{B8E2CE}37/88 & \cellcolor[HTML]{F8DAD7}25/88 \\
 & \textsc{mmBERT} & \cellcolor[HTML]{ABDDC4}4/8 & \cellcolor[HTML]{D5EEE2}2/8 & \cellcolor[HTML]{C0E6D3}3/8 & \cellcolor[HTML]{6CC499}7/8 & \cellcolor[HTML]{6CC499}7/8 & \cellcolor[HTML]{D5EEE2}2/8 & \cellcolor[HTML]{D5EEE2}2/8 & \cellcolor[HTML]{D5EEE2}2/8 & \cellcolor[HTML]{ABDDC4}4/8 & \cellcolor[HTML]{96D4B6}5/8 & \cellcolor[HTML]{ABDDC4}4/8 &  & \cellcolor[HTML]{AFDFC7}42/88 & \cellcolor[HTML]{F9DEDC}22/88 \\
\bottomrule
\end{tabular}
\caption{\textbf{By model pairs:} ASO test results for \textbf{destandardised tasks} over all models (RQ3, \cref{sec:RQ3}). Each cell contains $m/n$, where $m$ is the count of times the row model beats the column model (ASO $\varepsilon_\text{min}$ < 0.2), and $n$ is the number of tasks. Wins/Losses count the wins/losses of the row models, bold indicates the highest/lowest count, respectively.}\label{tab:sig-rq3-dstd}
\end{table*}

\begin{table*}
\small
\centering
\resizebox{\textwidth}{!}{
\begin{tabular}{ll|cccccccc}
\toprule
 &  & \textbf{\hc} & \textbf{\ner} & \textbf{\rte} & \textbf{\sa} & \textbf{\id} & \textbf{\tc} & \textbf{\ic} & \textbf{\pos} \\
\midrule
\multirow{5}{*}{\mini} & \luni & \cellcolor[HTML]{B3E0CA}5/11 & \cellcolor[HTML]{D1ECDF}3/11 & \cellcolor[HTML]{FFFFFF}0/11 & \cellcolor[HTML]{F0F9F4}1/11 & \cellcolor[HTML]{E0F3EA}2/11 & \cellcolor[HTML]{B3E0CA}5/11 & \cellcolor[HTML]{E0F3EA}2/11 & \cellcolor[HTML]{D1ECDF}3/11 \\
 & \diverse & \cellcolor[HTML]{D1ECDF}3/11 & \cellcolor[HTML]{A3DABF}6/11 & \cellcolor[HTML]{FFFFFF}0/11 & \cellcolor[HTML]{E0F3EA}2/11 & \cellcolor[HTML]{E0F3EA}2/11 & \cellcolor[HTML]{C2E6D4}4/11 & \cellcolor[HTML]{F0F9F4}1/11 & \cellcolor[HTML]{D1ECDF}3/11 \\
 & \para & \cellcolor[HTML]{B3E0CA}5/11 & \cellcolor[HTML]{D1ECDF}3/11 & \cellcolor[HTML]{FFFFFF}0/11 & \cellcolor[HTML]{E0F3EA}2/11 & \cellcolor[HTML]{D1ECDF}3/11 & \cellcolor[HTML]{B3E0CA}5/11 & \cellcolor[HTML]{E0F3EA}2/11 & \cellcolor[HTML]{FFFFFF}0/11 \\
 & \vanilla & \cellcolor[HTML]{FFFFFF}0/11 & \cellcolor[HTML]{FFFFFF}0/11 & \cellcolor[HTML]{FFFFFF}0/11 & \cellcolor[HTML]{FFFFFF}0/11 & \cellcolor[HTML]{F0F9F4}1/11 & \cellcolor[HTML]{FFFFFF}0/11 & \cellcolor[HTML]{E0F3EA}2/11 & \cellcolor[HTML]{F0F9F4}1/11 \\
 & \encname & \cellcolor[HTML]{F0F9F4}1/11 & \cellcolor[HTML]{FFFFFF}0/11 & \cellcolor[HTML]{FFFFFF}0/11 & \cellcolor[HTML]{FFFFFF}0/11 & \cellcolor[HTML]{FFFFFF}0/11 & \cellcolor[HTML]{FFFFFF}0/11 & \cellcolor[HTML]{F0F9F4}1/11 & \cellcolor[HTML]{F0F9F4}1/11 \\
\midrule
\multirow{5}{*}{\base} & \luni & \cellcolor[HTML]{66C195}10/11 & \cellcolor[HTML]{57BB8A}\textbf{11/11} & \cellcolor[HTML]{FFFFFF}0/11 & \cellcolor[HTML]{D1ECDF}3/11 & \cellcolor[HTML]{D1ECDF}3/11 & \cellcolor[HTML]{66C195}\textbf{10/11} & \cellcolor[HTML]{85CEAA}8/11 & \cellcolor[HTML]{66C195}10/11 \\
 & \diverse & \cellcolor[HTML]{A3DABF}6/11 & \cellcolor[HTML]{76C79F}9/11 & \cellcolor[HTML]{FFFFFF}0/11 & \cellcolor[HTML]{85CEAA}8/11 & \cellcolor[HTML]{76C79F}\textbf{9/11} & \cellcolor[HTML]{B3E0CA}5/11 & \cellcolor[HTML]{94D4B5}7/11 & \cellcolor[HTML]{85CEAA}8/11 \\
 & \para & \cellcolor[HTML]{A3DABF}6/11 & \cellcolor[HTML]{76C79F}9/11 & \cellcolor[HTML]{FFFFFF}0/11 & \cellcolor[HTML]{66C195}\textbf{10/11} & \cellcolor[HTML]{C2E6D4}4/11 & \cellcolor[HTML]{66C195}\textbf{10/11} & \cellcolor[HTML]{85CEAA}8/11 & \cellcolor[HTML]{C2E6D4}4/11 \\
 & \vanilla & \cellcolor[HTML]{A3DABF}6/11 & \cellcolor[HTML]{C2E6D4}4/11 & \cellcolor[HTML]{FFFFFF}0/11 & \cellcolor[HTML]{E0F3EA}2/11 & \cellcolor[HTML]{E0F3EA}2/11 & \cellcolor[HTML]{D1ECDF}3/11 & \cellcolor[HTML]{D1ECDF}3/11 & \cellcolor[HTML]{94D4B5}7/11 \\
 & \encname & \cellcolor[HTML]{FFFFFF}0/11 & \cellcolor[HTML]{E0F3EA}2/11 & \cellcolor[HTML]{E0F3EA}2/11 & \cellcolor[HTML]{E0F3EA}2/11 & \cellcolor[HTML]{FFFFFF}0/11 & \cellcolor[HTML]{F0F9F4}1/11 & \cellcolor[HTML]{FFFFFF}0/11 & \cellcolor[HTML]{94D4B5}7/11 \\
\midrule
 & \textsc{LuxemBERT} & \cellcolor[HTML]{E0F3EA}2/11 & \cellcolor[HTML]{E0F3EA}2/11 & \cellcolor[HTML]{F0F9F4}1/11 & \cellcolor[HTML]{D1ECDF}3/11 & \cellcolor[HTML]{C2E6D4}4/11 & \cellcolor[HTML]{D1ECDF}3/11 & \cellcolor[HTML]{57BB8A}\textbf{11/11} & \cellcolor[HTML]{57BB8A}\textbf{11/11} \\
 & \textsc{mmBERT} & \cellcolor[HTML]{57BB8A}\textbf{11/11} & \cellcolor[HTML]{B3E0CA}5/11 & \cellcolor[HTML]{57BB8A}\textbf{11/11} & \cellcolor[HTML]{E0F3EA}2/11 & \cellcolor[HTML]{FFFFFF}0/11 & \cellcolor[HTML]{B3E0CA}5/11 & \cellcolor[HTML]{C2E6D4}4/11 & \cellcolor[HTML]{C2E6D4}4/11 \\
\bottomrule
\end{tabular}}
\caption{\textbf{By task-model pairs:} ASO test results for \textbf{destandardised tasks} over all models (RQ3, \cref{sec:RQ3}). Each cell contains $m/n$, where $m$ is the count of models the row model beats on the column task (ASO $\varepsilon_\text{min}$ < 0.2), and $n$ is the number of models it is compared against. Bold indicates the best model(s) per task.}\label{tab:sig-rq3-dstd-tasks}
\end{table*}

\subsection{RQ3: Which encoder model is the best overall in terms of downstream performance and robustness? (\cref{sec:RQ3})
}\label{app:RQ3}
For this question, we compare all models.

\noindent\textbf{standard}: \cref{tab:sig-rq3-std} contains the results for standard test data, showing pairwise model wins and losses; \cref{tab:sig-rq3-std-tasks} shows model wins per task.

\noindent\textbf{destandardised}: \cref{tab:sig-rq3-dstd} contains the results for destandardised test data; \cref{tab:sig-rq3-dstd-tasks} shows model wins per task.

\end{document}